\documentclass[letterpaper]{article} 
\usepackage[preprint]{aaai2027}  
\usepackage[hyphens]{url}  
\usepackage{graphicx} 
\usepackage{natbib}  
\usepackage{caption} 
\usepackage{booktabs}
\usepackage{amsfonts}
\usepackage{amssymb}
\usepackage{amsmath}
\usepackage{algorithm}
\usepackage{algorithmic}
\usepackage{amsthm}
\usepackage[skins,breakable,listings]{tcolorbox}
\usepackage{newfloat}
\usepackage{listings}
\DeclareCaptionStyle{ruled}{labelfont=normalfont,labelsep=colon,strut=off} 
\floatstyle{ruled}
\newfloat{listing}{tb}{lst}{}
\floatname{listing}{Listing}
\usepackage{microtype}
\usepackage{placeins}
\usepackage{enumitem}
\definecolor{userbg}{HTML}{F4F8FB}
\definecolor{userframe}{HTML}{2C5E86}
\definecolor{draftbg}{HTML}{F5FFF5}
\definecolor{draftframe}{HTML}{2E8B57}
\definecolor{promptbg}{HTML}{FFF8F0}
\definecolor{promptframe}{HTML}{D2691E}
\definecolor{gridbg}{HTML}{F8F8F8}
\definecolor{gridframe}{HTML}{696969}

\newtcblisting{userbox}[1][]{
    colback=userbg, colframe=userframe,
    title=\textbf{User Request (Observation)},
    fonttitle=\sffamily\bfseries\footnotesize,
    boxrule=0.7pt, boxsep=0.5pt,
    left=2pt, right=2pt, top=1pt, bottom=1pt,
    before skip=3pt, after skip=3pt,
    listing only,
    listing options={basicstyle=\ttfamily\scriptsize, breaklines=true, columns=fixed, keepspaces=true},
    #1
}

\newtcblisting{draftbox}[1][]{
    colback=draftbg, colframe=draftframe,
    title=\textbf{Generated Proposal (\textsc{TRACE})},
    fonttitle=\sffamily\bfseries\footnotesize,
    boxrule=0.7pt, boxsep=0.5pt,
    left=2pt, right=2pt, top=1pt, bottom=1pt,
    before skip=3pt, after skip=3pt,
    listing only,
    listing options={basicstyle=\ttfamily\scriptsize, breaklines=true, columns=fixed, keepspaces=true},
    #1
}

\newtcblisting{promptbox}[1][]{
    colback=promptbg, colframe=promptframe,
    title=\textbf{Refinement Prompt},
    fonttitle=\sffamily\bfseries\footnotesize,
    boxrule=0.7pt, boxsep=0.5pt,
    left=2pt, right=2pt, top=1pt, bottom=1pt,
    before skip=3pt, after skip=3pt,
    listing only,
    listing options={basicstyle=\ttfamily\scriptsize, breaklines=true, columns=fixed, keepspaces=true},
    #1
}

\newtcblisting{gridbox}[1][]{
    colback=gridbg, colframe=gridframe,
    title=\textbf{Initial Observation (Grid)},
    fonttitle=\sffamily\bfseries\footnotesize,
    boxrule=0.7pt, boxsep=0.5pt,
    left=2pt, right=2pt, top=1pt, bottom=1pt,
    before skip=3pt, after skip=3pt,
    listing only,
    listing options={basicstyle=\ttfamily\scriptsize, breaklines=true, columns=fixed, keepspaces=true},
    #1
}

\newcommand{\trace}{\textsc{TRACE}}
\newcommand{\tautwo}{$\tau^2$-Bench}

\title{One More Step Makes a Difference: Trajectory Shaping via In-Context Self-Guidance for LLM Reinforcement Learning}
\author{
  Dongmin Li\textsuperscript{\rm 1}\equalcontrib, Hao Ma\textsuperscript{\rm 2}\equalcontrib,
  Weihao Zhang\textsuperscript{\rm 3}, Jinyuan Feng\textsuperscript{\rm 1}\thanks{Project lead.}, Jingjing Huang\textsuperscript{\rm 1},\\
  Zhiqiang Pu\textsuperscript{\rm 1}\corresponding, Tenghai Qiu\textsuperscript{\rm 1},
  Feimo Li\textsuperscript{\rm 1}, Xiwen Ma\textsuperscript{\rm 1}
}
\affiliations{
  \textsuperscript{\rm 1}Institute of Automation, Chinese Academy of Sciences\\
  \textsuperscript{\rm 2}Tencent Hunyuan\\
  \textsuperscript{\rm 3}School of Advanced Interdisciplinary Sciences, University of Chinese Academy of Sciences\\
  \textsuperscript{\rm 1}95 Zhongguancun East Road, Haidian District, Beijing 100190, China\\
  \textsuperscript{\rm 2}33 Haitian 2nd Road, Nanshan District, Shenzhen 518054, China\\
  \textsuperscript{\rm 3}1 Yanqihu East Road, Huairou District, Beijing 101408, China\\
  lidongmin2023@ia.ac.cn, howiema@tencent.com
}

\newtcblisting{suppuserbox}[1][]{
    colback=userbg, colframe=userframe,
    title=\textbf{User Request (Observation)},
    fonttitle=\sffamily\bfseries\footnotesize,
    breakable, boxrule=0.8pt,
    left=3pt, right=3pt, top=2pt, bottom=2pt,
    listing only,
    listing options={basicstyle=\ttfamily\scriptsize, breaklines=true, columns=fullflexible, keepspaces=true},
    #1
}
\newtcblisting{suppdraftbox}[1][]{
    colback=draftbg, colframe=draftframe,
    title=\textbf{Generated Proposal (\textsc{TRACE})},
    fonttitle=\sffamily\bfseries\footnotesize,
    breakable, boxrule=0.8pt,
    left=3pt, right=3pt, top=2pt, bottom=2pt,
    listing only,
    listing options={basicstyle=\ttfamily\scriptsize, breaklines=true, columns=fullflexible, keepspaces=true},
    #1
}
\newtcblisting{supppromptbox}[1][]{
    colback=promptbg, colframe=promptframe,
    title=\textbf{Refinement Prompt},
    fonttitle=\sffamily\bfseries\footnotesize,
    breakable, boxrule=0.8pt,
    left=3pt, right=3pt, top=2pt, bottom=2pt,
    listing only,
    listing options={basicstyle=\ttfamily\scriptsize, breaklines=true, columns=fullflexible, keepspaces=true},
    #1
}
\newtcblisting{suppgridbox}[1][]{
    colback=gridbg, colframe=gridframe,
    title=\textbf{Initial Observation (Grid)},
    fonttitle=\sffamily\bfseries\footnotesize,
    breakable, boxrule=0.8pt,
    left=3pt, right=3pt, top=2pt, bottom=2pt,
    listing only,
    listing options={basicstyle=\ttfamily\scriptsize, breaklines=true, columns=fullflexible, keepspaces=true},
    #1
}

\begin{document}
\raggedbottom

\maketitle

\begin{abstract}
We propose a simple and effective method. When all rollouts for a prompt fail and receive the same reward, Group Relative Policy Optimization (GRPO) assigns each trajectory zero relative advantage. On selected training trajectories, the policy uses its own drafts to refine its actions, so \trace{} needs no teacher or reference solution. GRPO uses the reward from the completed trajectory to train the policy only on the actions it took. In one FrozenLake run, about 25\% of prompts yielded only failed trajectories near step 150 under \trace{}, compared with 40\% under GRPO. Even accounting for the time spent drafting, \trace{} scored 9.2 percentage points higher on FrozenLake validation after one hour of training, averaged over five seeds. At evaluation, the agent acts directly in a single pass. Under this protocol, \trace{} improved final success rates over GRPO by 12.8 percentage points on FrozenLake, 7.5--12.5 across the four BFCL v4 splits, and 12.5--15.0 across the three \tautwo{} domains.
\end{abstract}

\begin{links}
  \link{Code}{https://github.com/Andyldm/trace-grpo}
\end{links}

\section{Introduction}
In reinforcement learning with verifiable rewards (RLVR), an agent may spend several turns gathering information and calling tools before its work is checked \cite{schick2024toolformer,patil2024berkeley,wang2025ragen,zhou2024archer}. With a binary terminal reward, a successful trajectory earns 1, but an early mistake in tool selection and a missing argument on the final call can both yield 0. Group Relative Policy Optimization (GRPO) compares returns across attempts at the same task \cite{shao2024deepseekmath,yu2025dapo}. Near step 150 in one FrozenLake run, all 4 rollouts failed for roughly 40\% of prompts (Figure~\ref{fig:rollout_composition}). Every trajectory in those groups received zero relative advantage. A single success among the failures would have given GRPO a reward difference to learn from.

In one of our airline rollouts, the agent chose the right lookup tool but entered \texttt{unknown} as the reservation ID. When it reviewed the proposed call alongside the conversation, it asked the passenger for the missing ID before attempting the lookup.

\trace{} (\textbf{TR}ajectory Shaping vi\textbf{A} In-\textbf{C}ontext Self-Guidanc\textbf{E}) uses this extra decision step during training. On selected trajectories, the policy drafts a candidate action at each step, then uses the draft and current observation to choose the action it executes. GRPO uses the original trajectory reward to update the policy on the tokens of the executed actions. The policy supplies its own proposals without a teacher, reference trajectories, or step-level labels.

In the FrozenLake comparison in Figure~\ref{fig:rollout_composition}, all 4 rollouts failed for about 25\% of prompts under \trace{}, compared with 40\% under GRPO near step 150. Drafting takes time, but even under a one-hour training budget, \trace{} scored 9.2 percentage points higher on FrozenLake validation, averaged over five seeds. At evaluation, the agent generates each action in a single pass. Under this protocol, \trace{} improved final success rates over GRPO on grid navigation (FrozenLake), structured function calling (BFCL v4), and multi-turn customer service (\tautwo{}).
\begin{figure*}[t]
  \centering
  \includegraphics[width=0.92\linewidth,height=0.52273\linewidth]{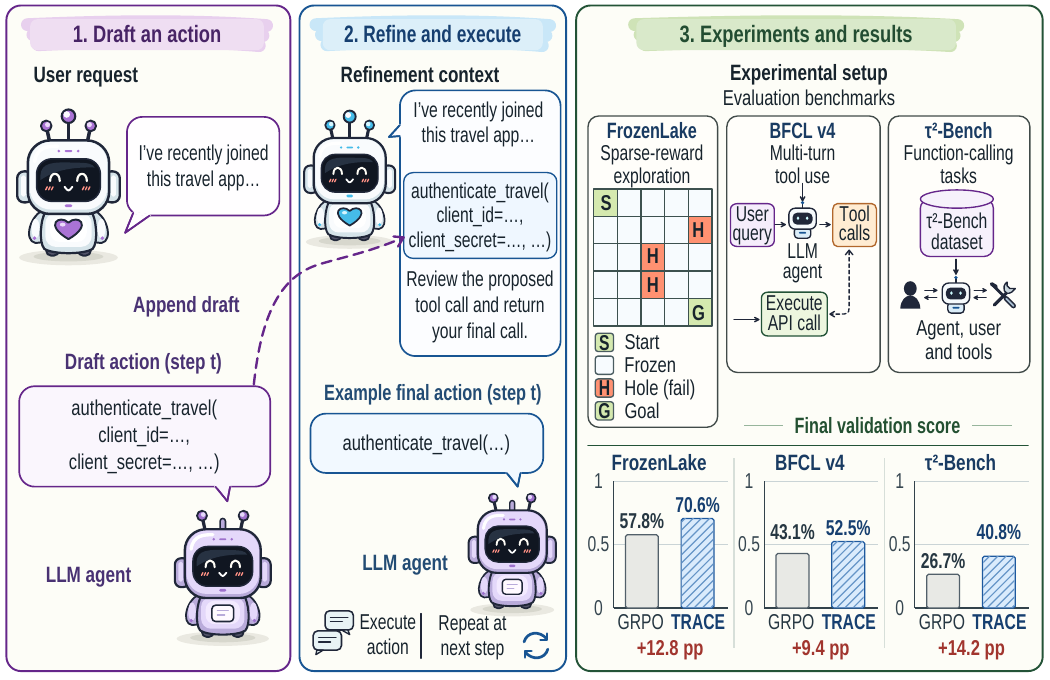}
  \caption{\trace{} uses a draft to generate a final action within the same environment step on its guidance branch (1--2). Only the final action is executed. Bars show final validation scores on three benchmarks (3).}
  \label{fig:overall_framework}
\end{figure*}

\section{Related Work}

\paragraph{Sparse Rewards and Process Supervision.}
Even a failed trajectory can supply a training signal if it achieves a different goal, as in hindsight relabeling \cite{andrychowicz2017hindsight}. Reward models can learn from human preferences over complete outputs, including summaries \cite{stiennon2020learning} and responses to instructions \cite{ouyang2022training}. Process supervision provides finer-grained feedback through judgments of individual reasoning steps \cite{lightman2023lets}. \trace{} keeps the task's original outcome reward and changes how trajectories are collected, so that attempts at the same task can yield different returns for GRPO to compare.

\paragraph{Privileged Information and Distillation.}
Privileged information can guide a learner during training \cite{pinto2018asymmetric}. In on-policy distillation, a teacher supplies token-level targets on sequences sampled by the student \cite{agarwal2024policy,li2026rethinking}. OPSD uses the same model in both roles and gives the teacher access to a reference solution \cite{zhao2025opsd}. SAGE addresses a problem close to ours: when a group of sampled solutions all fail, the model draws on a reference solution to generate a hint \cite{liao2025sage}. In \trace{}, the rollout policy sees the current observation and proposes a concrete next action, such as a tool call. It can do so even when no reference trajectory is available.

SEED-GRPO scales policy updates according to the semantic entropy of answers sampled for each prompt \cite{chen2025seedgrpo}. AEPO uses entropy to allocate rollout samples and weight policy updates \cite{dong2025agentic}. T$^2$PO prompts further reasoning when uncertainty stops changing and resamples turns that make little progress \cite{t2po2025}. SimpleTIR filters training trajectories containing a turn that produces neither code nor a final answer \cite{xue2025simpletir}. At inference, DeepConf uses model confidence to filter reasoning traces \cite{fu2025deepconf}.

\paragraph{Reasoning and Self-Correction.}
Chain-of-thought prompting and ReAct use intermediate reasoning to produce an answer or choose an action \cite{wei2022chain,yao2022react}. STaR, Quiet-STaR, and DeepSeek-R1 train models to generate such reasoning \cite{zelikman2022star,zelikman2024quiet,deepseek2025r1}. Self-Refine and Reflexion revisit earlier attempts using feedback \cite{madaan2023self,shinn2023reflexion}, though self-correction can be unreliable without external feedback \cite{huang2023large}.

Two training methods are particularly close to \trace{}. SCoRe gives a reward bonus when a model corrects an initially wrong answer on a second attempt \cite{kumar2025score}. Re-ReST uses environmental feedback on an initial output, such as a failed unit test, to produce revised examples for self-training \cite{dou2024rerest}. In \trace{}, the draft is part of an ongoing rollout. The policy conditions on its draft and samples a final action. Only that action reaches the environment. GRPO uses the trajectory return to update the policy on the final-action tokens, whether the policy copied the draft or revised it. At deployment, the agent acts directly.

\section{Method}
\label{sec:method}

We model interaction as an MDP with dialogue context $o_t$, text action $a_t$, and reward $r_t$. In standard rollouts, $a_t \sim \pi_{\theta_{\text{old}}}(\cdot|o_t)$. At the start of each training trajectory, \trace{} draws $u \sim \mathrm{Uniform}(0,1)$ once and uses the selected branch at every step (Figure~\ref{fig:overall_framework}):
\begin{itemize}
    \item \textbf{Standard branch ($u \ge \rho$):} directly execute $a_t \sim \pi_{\theta_{\text{old}}}(\cdot|o_t)$.
    \item \textbf{Guidance branch ($u < \rho$):} first sample a non-executed action proposal $d_t \sim \pi_{\theta_{\text{old}}}(\cdot|o_t)$, append a refinement prompt, and sample $a_t \sim \pi_{\theta_{\text{old}}}(\cdot|[o_t,d_t,\text{Prompt}_{\text{refine}}])$. Only $a_t$ is executed.
\end{itemize}
During GRPO/PPO optimization \cite{schulman2017proximal,shao2024deepseekmath}, log-probabilities, ratios, KL terms, and policy gradients are computed for the final-action tokens generated after the proposal-refine context. Proposal tokens serve as rollout context for this computation. Algorithm~\ref{alg:trace} summarizes the procedure.

The proposal is deliberately action-level. In BFCL and \tautwo{} it is a candidate function-call sequence or tool-call scaffold; in FrozenLake it is a candidate next move. The intermediate object has the same semantic type as the final action and is never sent to the environment. Thus the environment transition remains $P(o_{t+1}|o_t,a_t)$, while the policy conditions on an augmented observation. The training objective is the standard clipped GRPO surrogate with a mask over optimized tokens,
\begin{equation}
\begin{split}
\mathcal{L}_i=-\frac{1}{M_i}\sum_{t,k}&\min(w_k\hat{A}_i,\mathrm{clip}(w_k,1{-}\varepsilon,1{+}\varepsilon)\hat{A}_i)m_k\\
&+\beta\mathrm{KL},
\end{split}
\end{equation}
where the sum runs over steps $t$ and response tokens $k$ of trajectory $i$, $\hat{A}_i$ is the group-normalized advantage of trajectory $i$, $w_k=\pi_\theta(y_k\mid \tilde{o}_t,y_{<k})/\pi_{\theta_{\text{old}}}(y_k\mid \tilde{o}_t,y_{<k})$ is the token-level importance ratio, $m_k=\mathbb{I}[\text{token }k\in a_t]$ indexes final-action tokens, $M_i=\sum_k m_k$ counts optimized tokens, $\varepsilon$ is the clip range (Table~\ref{tab:hyperparameters}), and the KL penalty is computed against $\pi_{\text{ref}}$ on the same masked tokens. The mask excludes the log-probabilities of sampled proposal tokens from the loss. At test time the policy takes the direct-action branch at every step.

We use $\rho=0.4$ (Table~\ref{tab:hyperparameters}). In a three-seed FrozenLake ablation, proposal-free validation scores averaged over checkpoints and seeds were $0.424$, $0.447$, $0.422$, and $0.394$ for $\rho=0.2$, $0.4$, $0.6$, and $1.0$, respectively. The mean final scores at $\rho=1.0$ and $\rho=0.4$ were similar ($0.617$ and $0.620$, respectively), but $\rho=0.4$ scored higher on average over training.

The rollout policy generates its own proposals without reference solutions or a verifier. These proposals cost extra tokens during training, so we measure sample efficiency in environment steps.

The refinement prompt depends on the task. For tool use, it asks the model to check the proposed calls for errors and return its final calls in executable form. For FrozenLake, it asks for the next move.

\begin{algorithm}[t]
\caption{\trace{} with GRPO}
\label{alg:trace}
\begin{algorithmic}[1]
\REQUIRE $\pi_\theta$, $\pi_{\text{ref}}$, environment $\mathcal{E}$, guidance ratio $\rho$, group size $G$, clip range $\varepsilon$, KL coefficient $\beta$, iterations $N$
\FOR{iteration $= 1$ to $N$}
    \STATE $\pi_{\theta_{\text{old}}} \leftarrow \pi_\theta$
    \FOR{all prompts $x$ in training batch}
        \FOR{$i = 1$ to $G$}
            \STATE Sample $u \sim \mathrm{Uniform}(0,1)$ for trajectory $i$
            \FOR{step $t = 0, 1, \ldots$ until done}
                \IF{$u < \rho$}
                    \STATE $d_t \sim \pi_{\theta_{\text{old}}}(\cdot \mid o_t)$; $\tilde{o}_t \leftarrow [o_t, d_t, \text{Prompt}_{\text{refine}}]$
                    \STATE $a_t \sim \pi_{\theta_{\text{old}}}(\cdot \mid \tilde{o}_t)$
                \ELSE
                    \STATE $a_t \sim \pi_{\theta_{\text{old}}}(\cdot \mid o_t)$; $\tilde{o}_t \leftarrow o_t$
                \ENDIF
                \STATE Execute $a_t$; append $(\tilde{o}_t, a_t, r_t)$ to trajectory $i$
            \ENDFOR
        \ENDFOR
    \ENDFOR
    \STATE Update $\theta$ with GRPO on final-action tokens plus KL to $\pi_{\text{ref}}$
\ENDFOR
\end{algorithmic}
\end{algorithm}

\trace{} is implemented as a rollout-side wrapper around an existing GRPO trainer, leaving the optimizer and reward interface untouched.

\subsection{Mechanism Analysis}
\label{sec:theory}

\trace{} is designed for states where the base model has partial task knowledge but struggles to assemble a successful action in one direct generation. Let $\mathcal{A}^*$ denote the set of final actions that advance the trajectory toward task success. We call proposals \emph{useful} in a state if they raise the expected probability of sampling an action in $\mathcal{A}^*$ by a margin $\delta>0$:
\begin{equation}
\begin{split}
&\mathbb{E}_{d_t \sim \pi_{\theta}(\cdot|o_t)}\big[\pi_\theta(a_t\in\mathcal{A}^*|o_t,d_t,\text{Prompt}_{\text{refine}})\big] \\
&\quad \ge \pi_\theta(a_t\in\mathcal{A}^*|o_t)+\delta .
\end{split}
\end{equation}
When this holds, a guided step is more likely to produce an action in $\mathcal{A}^*$. Whether this changes the terminal reward depends on the rest of the trajectory. For a given prompt, suppose the change in sampled actions raises the probability $p$ of eventual success. With $G>1$ independent rollouts and binary terminal rewards, the probability that all fail is $(1-p)^G$. The probability of observing both outcomes is $1-(1-p)^G-p^G$. As $p$ increases within the low-success regime ($p<1/2$), all-failed groups become less frequent and mixed groups more frequent. Figure~\ref{fig:rollout_composition} tracks these outcomes during training.

On guided steps, the GRPO update treats the sampled draft as fixed context and scores the final action under the same context used to sample it. On direct steps, the update scores the action given the observation alone. Both branches train the same parameters. We assess the resulting direct policy by disabling proposals at evaluation. The KL and entropy curves describe training under the contexts each method encounters.
\section{Experiments}

We evaluate \trace{}+GRPO against vanilla GRPO on FrozenLake from Gymnasium (Qwen3-0.6B) \cite{towers2024gymnasium,qwen3}, four BFCL v4 sub-benchmarks (Missing Function, Missing Parameter, Long Context, Base; Qwen3-8B) \cite{patil2024berkeley,qwen3}, and \tautwo{} Retail/Telecom/Airline (Qwen3-8B) \cite{tau2bench2025,qwen3}. Validation uses the same direct-action inference path for both methods. Core hyperparameters are listed in Table~\ref{tab:hyperparameters}. Because \trace{} samples extra proposal tokens during training, sample-efficiency results are reported in environment steps.

The three families isolate pathfinding exploration (FrozenLake), structured tool-call generation (BFCL v4), and realistic customer-service dialogue (\tautwo{}). For BFCL and \tautwo{}, the tables use final raw validation points and the curves show EMA-smoothed trends for readability; for FrozenLake, we run five independent seeds per method and report both per-run scores and the mean.

\begin{table}[t]
  \caption{Core hyperparameters for \trace{} and GRPO baselines.}
  \label{tab:hyperparameters}
  \centering
  \small
  \begin{tabular}{@{}lcc@{}}
    \toprule
    \textbf{Hyperparameter} & \textbf{FrozenLake} & \textbf{BFCL/\tautwo{}} \\
    \midrule
    Guidance ratio $\rho$ & 0.4 & 0.4 \\
    KL coefficient $\beta$ & 0.001 & 0.001 \\
    Clip range $\varepsilon$ & 0.2 & 0.2 \\
    Learning rate & $7{\times}10^{-7}$ & $1{\times}10^{-6}$ \\
    Group size $G$ & 4 & 8 \\
    Max response length & 10240 & 12288 \\
    PPO max tokens/GPU & 16384 & 20480 \\
    \bottomrule
  \end{tabular}
\end{table}

\paragraph{Compute and assets.}
Training was conducted on nodes with 8 NVIDIA A6000 GPUs (48\,GB each). BFCL and \tautwo{} runs are substantially more expensive than FrozenLake because they use the 8B model, longer contexts, and multi-turn tool-use rollouts; preliminary hyperparameter sweeps preceded the final configurations reported here. Qwen3 models are released under Apache 2.0; BFCL v4 is Apache 2.0; \tautwo{} and Gymnasium/FrozenLake are MIT-licensed.

\subsection{FrozenLake}
\begin{figure}[htbp]
  \centering
  \includegraphics[width=\linewidth]{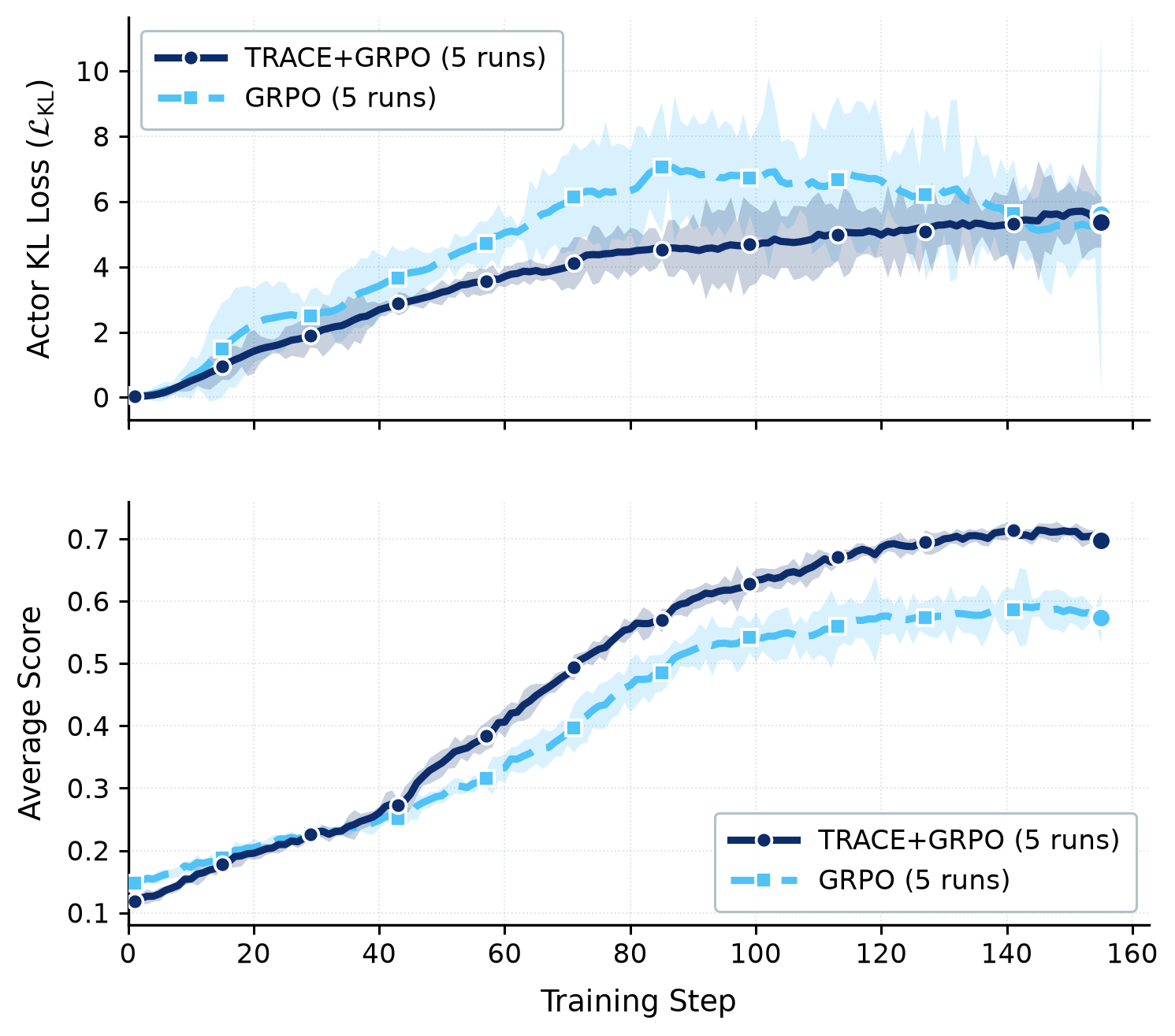}
  \caption{FrozenLake training curves (5 runs). Top: actor KL. Bottom: mean episode score.}
  \label{fig:frozenlake_score}
\end{figure}

FrozenLake is a compact Gymnasium diagnostic task for sparse-reward exploration \cite{towers2024gymnasium}: many action sequences receive no intermediate feedback, and GRPO groups can easily collapse into all-failed samples. Using 5 independent runs per method, \trace{} improves final validation score by 12.8 absolute points ($p<0.01$, Welch's $t$-test) and converges faster (Figure~\ref{fig:frozenlake_score}, Table~\ref{tab:frozenlake_runs}). The gain is consistent across seeds.

\begin{table}[htbp]
  \centering
  \small
  \caption{Final validation scores on FrozenLake across 5 independent runs.}
  \label{tab:frozenlake_runs}
  \begin{tabular}{@{}lcc@{}}
    \toprule
    \textbf{Run} & \textbf{TRACE+GRPO} & \textbf{GRPO Baseline} \\
    \midrule
    1 & 0.7000 & 0.6400 \\
    2 & 0.7000 & 0.6100 \\
    3 & 0.7100 & 0.5100 \\
    4 & 0.7000 & 0.5100 \\
    5 & 0.7200 & 0.6200 \\
    \midrule
    \textbf{Mean} & \textbf{0.7060} & \textbf{0.5780} \\
    \bottomrule
  \end{tabular}
\end{table}

\subsection{BFCL v4}
\begin{figure}[htbp]
  \centering
  \includegraphics[width=\linewidth]{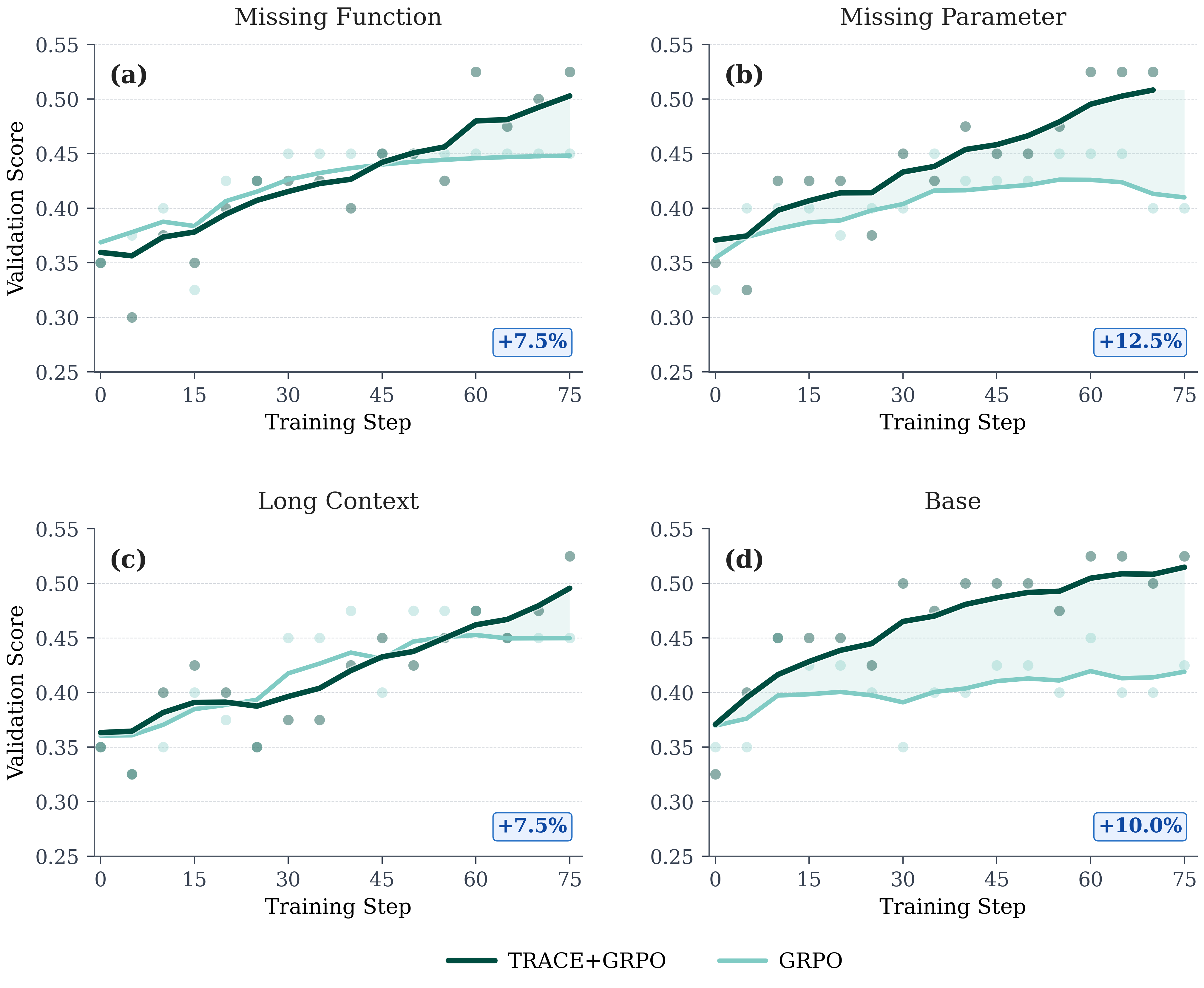}
  \caption{BFCL v4 validation curves. Markers are raw scores; lines are EMA-smoothed trends; badges report final raw-score gaps.}
  \label{fig:bfcl_dynamics}
\end{figure}

BFCL v4 requires the model to track dialogue state, select valid functions, and supply their arguments across turns \cite{patil2024berkeley}. Each of the four evaluation splits contains 40 tasks. In the final evaluation, \trace{} solved 21 tasks on each split, improving on GRPO by 7.5 to 12.5 percentage points (Table~\ref{tab:bfcl_results}). The largest gain was on Missing Parameter, where GRPO solved 16 tasks. Figure~\ref{fig:bfcl_dynamics} shows how the scores evolved during training.

\begin{table}[htbp]
  \centering
  \small
  \caption{BFCL v4 final validation scores (Qwen3-8B).}
  \label{tab:bfcl_results}
  \begin{tabular}{@{}lccc@{}}
    \toprule
    \textbf{Sub-benchmark} & \textbf{GRPO} & \textbf{TRACE} & \textbf{$\Delta$} \\
    \midrule
    Missing Function & 45.0 & 52.5 & +7.5 \\
    Missing Parameter & 40.0 & 52.5 & +12.5 \\
    Long Context & 45.0 & 52.5 & +7.5 \\
    Base & 42.5 & 52.5 & +10.0 \\
    \bottomrule
  \end{tabular}
\end{table}

\begin{figure}[htbp]
  \centering
  \includegraphics[width=0.88\linewidth]{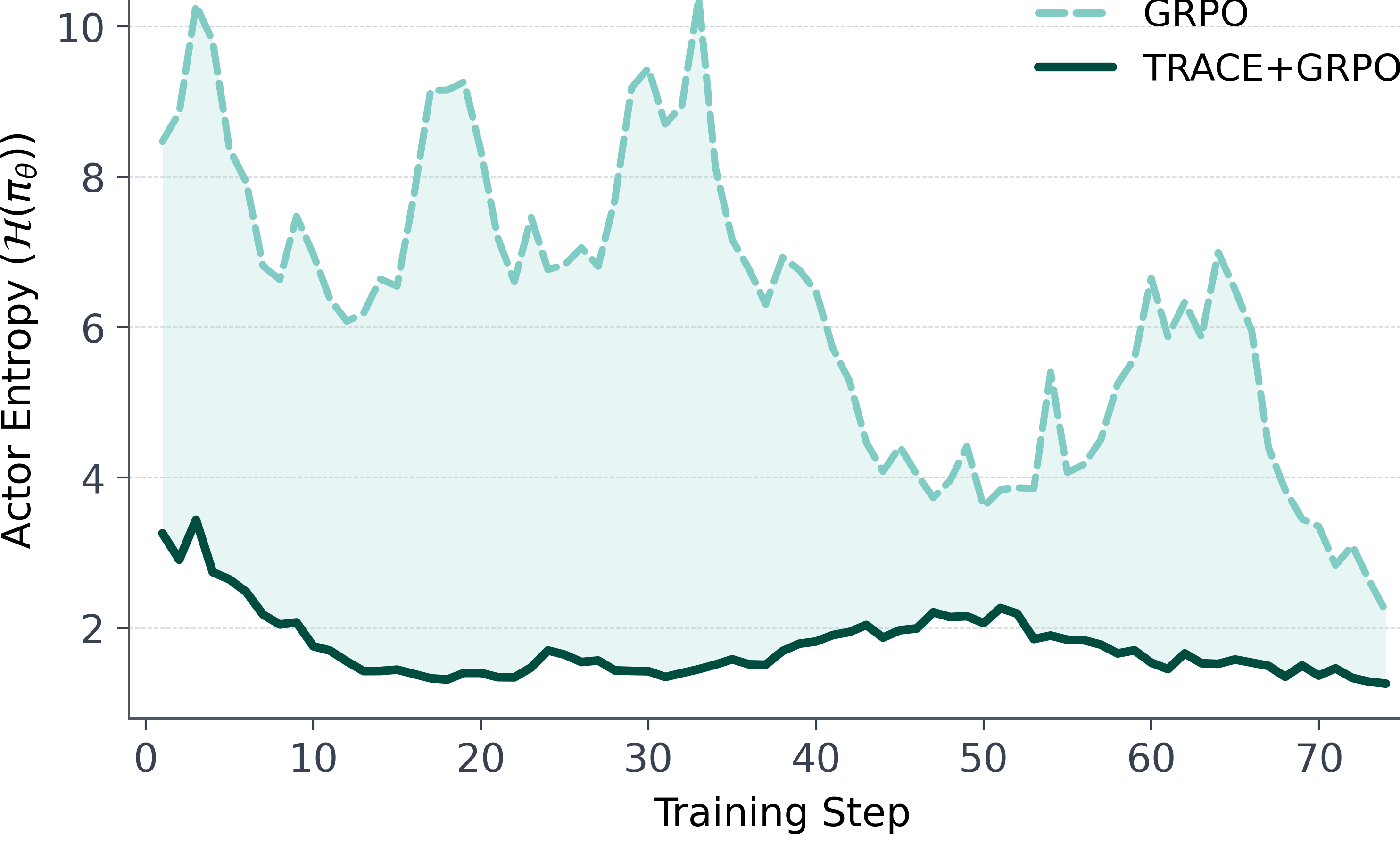}
  \caption{BFCL v4 actor entropy during training for GRPO and \trace{}+GRPO.}
  \label{fig:bfcl_entropy}
\end{figure}

\paragraph{Actor Entropy Dynamics.} On BFCL v4, actor entropy was lower under \trace{} throughout training. The gap was widest early on, when GRPO's entropy fluctuated sharply and entropy under \trace{} fell to about 1.5 (Figure~\ref{fig:bfcl_entropy}).

\subsection{\tautwo{}}
\begin{figure}[htbp]
  \centering
  \includegraphics[width=\linewidth]{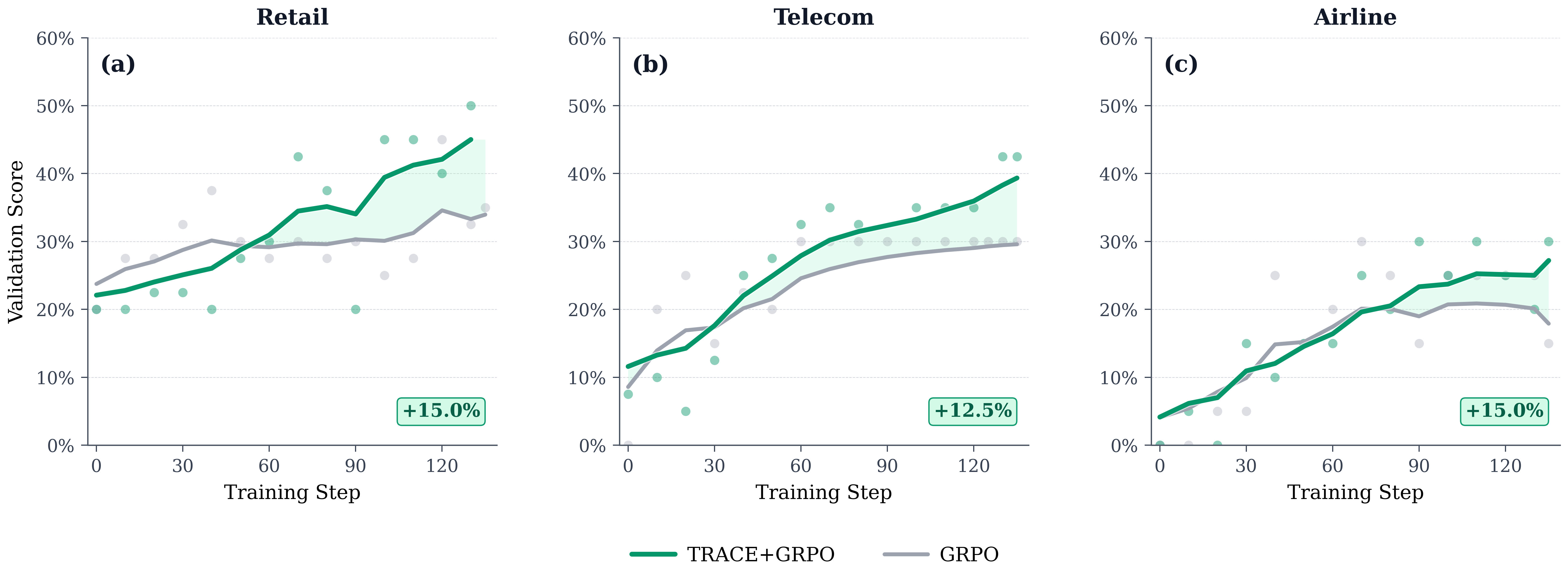}
  \caption{\tautwo{} validation curves across Retail, Telecom, and Airline.}
  \label{fig:tau2bench}
\end{figure}

\tautwo{} \cite{tau2bench2025} evaluates conversational agents in realistic customer-service domains. \trace{} outperforms GRPO in all three domains (Table~\ref{tab:tau2bench_results}, Figure~\ref{fig:tau2bench}): Retail 50.0 vs.\ 35.0 (+15.0 points), Telecom 42.5 vs.\ 30.0 (+12.5 points), and Airline 30.0 vs.\ 15.0 (+15.0 points). The consistent gains across distinct action schemas suggest that action-proposal conditioning transfers beyond benchmark-style function calling.

\begin{table}[htbp]
  \centering
  \small
  \caption{\tautwo{} final raw validation scores (Qwen3-8B).}
  \label{tab:tau2bench_results}
  \begin{tabular}{@{}lccc@{}}
    \toprule
    \textbf{Domain} & \textbf{GRPO} & \textbf{TRACE} & \textbf{$\Delta$} \\
    \midrule
    Retail & 35.0 & 50.0 & +15.0 \\
    Telecom & 30.0 & 42.5 & +12.5 \\
    Airline & 15.0 & 30.0 & +15.0 \\
    \bottomrule
  \end{tabular}
\end{table}

\subsection{Rollout Diagnostics}

\begin{figure}[htbp]
  \centering
  \includegraphics[width=\linewidth]{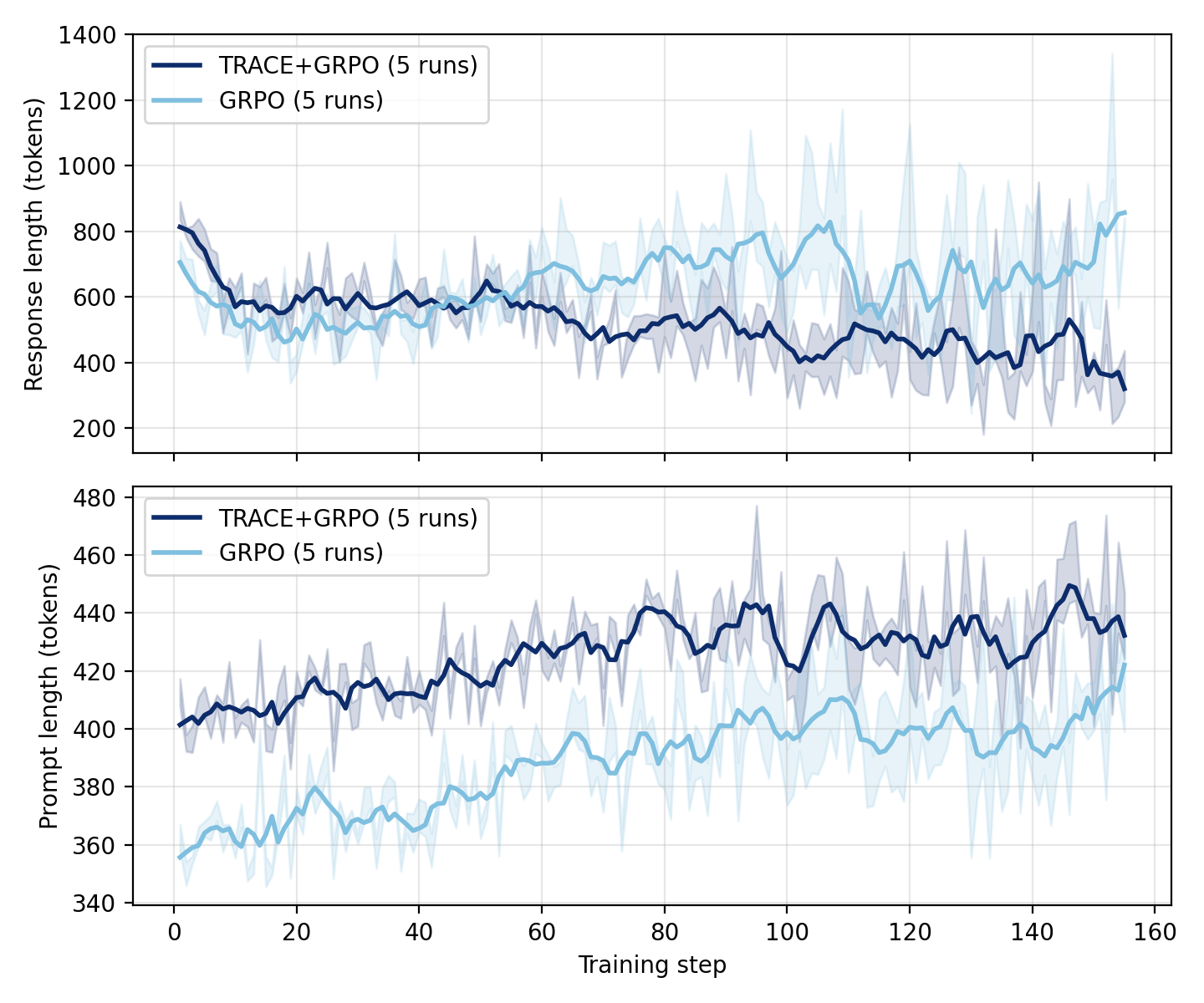}
  \caption{FrozenLake length diagnostics across 5 runs. \trace{} yields shorter final-action responses.}
  \label{fig:length_diagnostics}
\end{figure}

On FrozenLake, the proposal and refinement prompt lengthen the input to the policy, while the final actions it generates are shorter (Figure~\ref{fig:length_diagnostics}).

\begin{figure}[t]
  \centering
  \includegraphics[width=\linewidth]{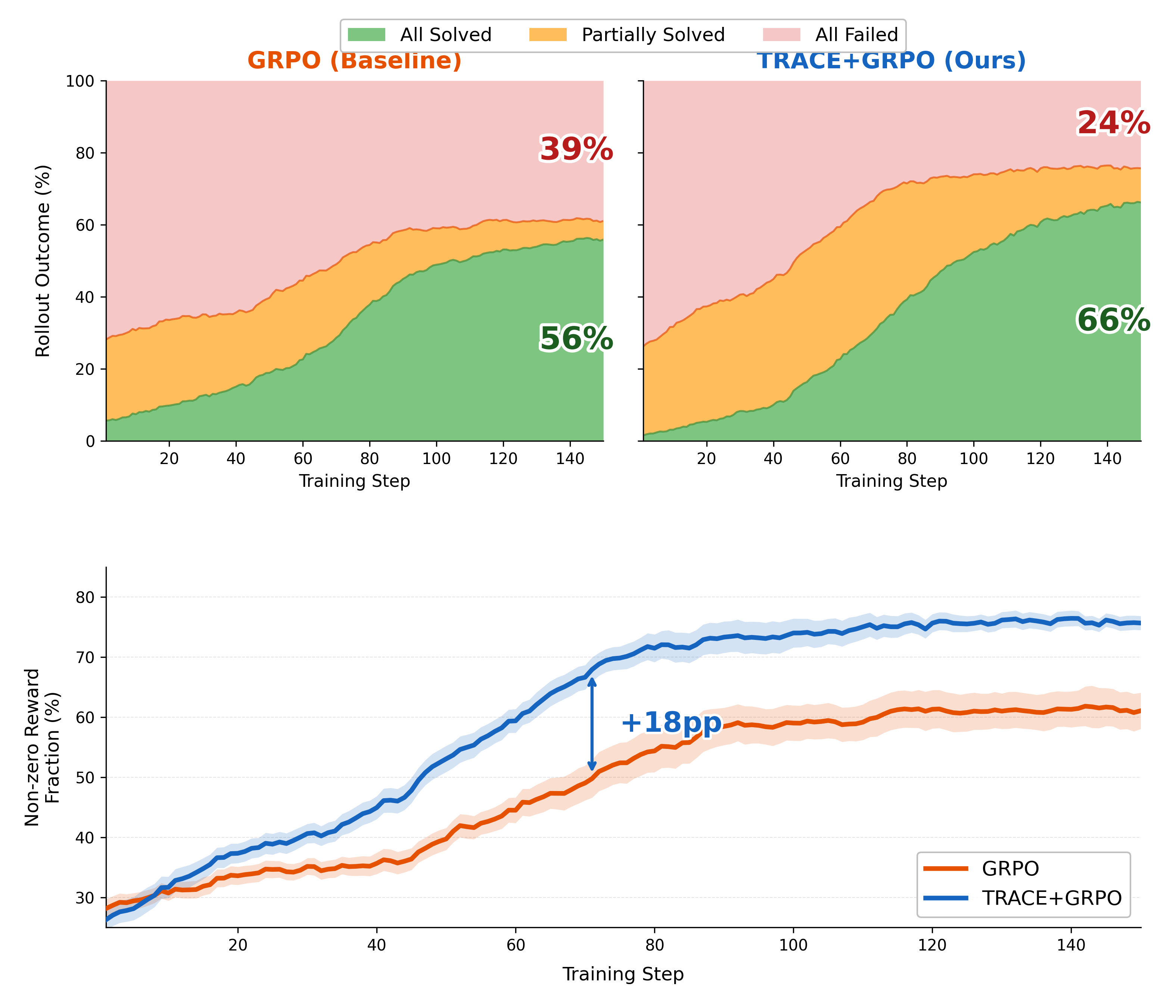}
  \caption{FrozenLake rollout composition (steps 1--150). The top panels group prompts by how many rollouts succeeded (all, some, or none). The bottom panel shows the percentage of prompts with at least one successful rollout.}
  \label{fig:rollout_composition}
\end{figure}

Near step 150 in the FrozenLake run shown in Figure~\ref{fig:rollout_composition}, roughly 40\% of prompts under GRPO produced only failed trajectories, compared with 25\% under \trace{}. More prompts under \trace{} produced a mix of successes and failures. These mixed groups are the ones in which the binary task reward gives GRPO a basis for comparing trajectories. Around step~70, the fraction of prompts with at least one successful rollout was about 18 percentage points higher under \trace{} than under GRPO.

\subsection{Action Proposal Ablations}

On FrozenLake, \trace{} outperformed two controls that discarded the draft (Table~\ref{tab:proposal_controls}). Direct resampling reused the original observation. The empty proposal control retained the refinement instruction.

\begin{table}[htbp]
  \centering
  \caption{FrozenLake validation without proposals. Each row averages a different set of three paired seeds.}
  \label{tab:proposal_controls}
  \small
  \begin{tabular}{@{}lrrr@{}}
    \toprule
    \textbf{Comparison} & \textbf{Control} & \textbf{\trace{}} & \textbf{$\Delta$ (pp)} \\
    \midrule
    Direct resampling & 0.560 & 0.620 & +6.0 \\
    Empty proposal    & 0.550 & 0.680 & +13.0 \\
    \bottomrule
  \end{tabular}
\end{table}

In a separate ablation with $G=16$ and one GPU per run, we replaced the policy's draft with a move sampled uniformly from the four directions. \trace{} outperformed this control on all three seeds. At step~156, mean validation success without proposals was 74.7\% for \trace{} and 71.0\% for the random control, a difference of 3.7 percentage points.

\subsection{CoT Ablation and Equal Wall-Clock Comparison}

We compare \trace{}+GRPO with vanilla GRPO and a chain-of-thought (CoT) baseline on FrozenLake \cite{wei2022chain}. All three use the same base model. CoT+GRPO generates free-form reasoning before acting, whereas \trace{} drafts a candidate move. We also compare validation scores at matched training times to account for the cost of generating intermediate tokens.

\begin{figure}[t]
  \centering
  \includegraphics[width=\linewidth]{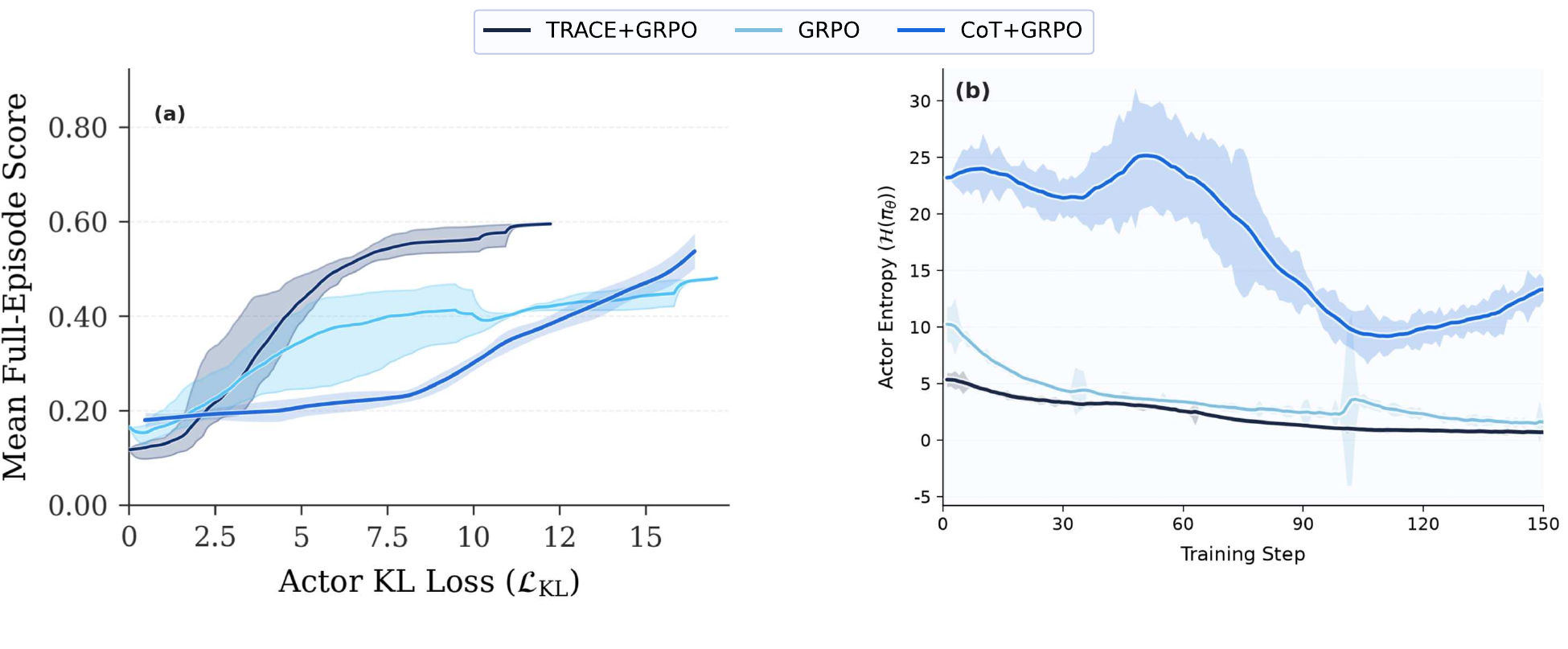}
  \caption{FrozenLake training dynamics with CoT baseline (5 seeds). (a) Actor KL vs.\ mean episode score. (b) Actor entropy. Curves show seed-averaged means; shaded regions denote $\pm$1 SEM.}
  \label{fig:frozenlake_dynamics}
\end{figure}

\paragraph{Reward--KL Trade-off.} Figure~\ref{fig:frozenlake_dynamics}(a) plots mean episode score against actor KL. At an actor KL of about 8, \trace{}+GRPO scored above 0.5, GRPO about 0.4, and CoT+GRPO just over 0.2. CoT+GRPO reached a score of 0.5 only at a substantially higher KL.

\paragraph{Actor Entropy Dynamics.} Policy entropy can fall sharply early in reinforcement learning for reasoning models \cite{cui2025entropy}. Over the first 150 FrozenLake training steps, \trace{}+GRPO had the lowest actor entropy of the three methods (Figure~\ref{fig:frozenlake_dynamics}(b)). CoT+GRPO started near 23, peaked near 25 around step 50, and declined sharply after step 60. Its entropy remained above both other methods throughout.

\begin{figure}[t]
  \centering
  \includegraphics[width=\linewidth]{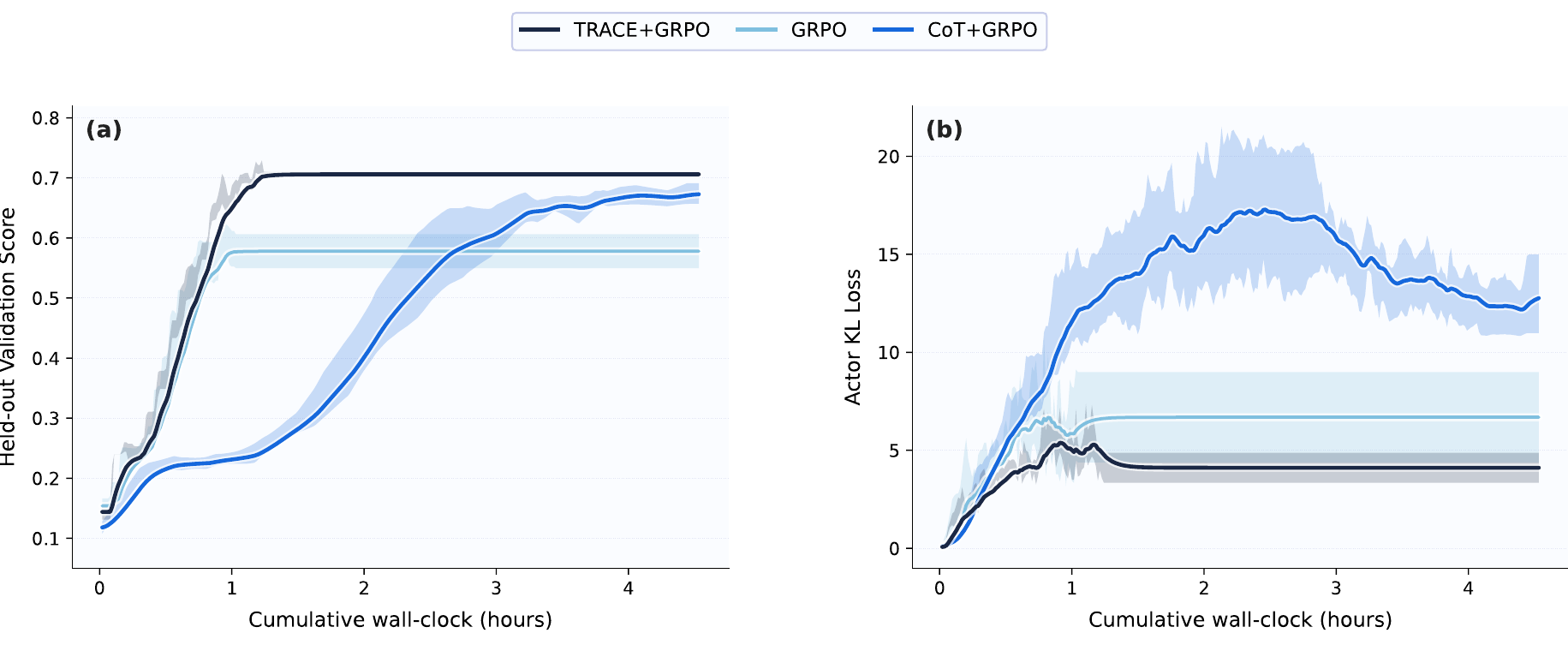}
  \caption{Equal wall-clock comparison on FrozenLake with CoT ablation (5 seeds). (a) Test-split validation score. (b) Actor KL loss. Lines show smoothed means across seeds, with each run contributing its last recorded value after training ends. Shading denotes $\pm$1 SEM.}
  \label{fig:equal_wallclock_cot}
\end{figure}

\paragraph{Equal Wall-Clock Comparison.}
Under a one-hour FrozenLake training budget, the mean held-out score across five seeds was 0.674 for \trace{}+GRPO and 0.582 for GRPO, using the last available evaluation within budget for each run. At the four-hour budget, CoT+GRPO scored about 0.67. All GRPO and \trace{}+GRPO runs had already finished, with mean final scores of 0.578 and 0.706, respectively (Figure~\ref{fig:equal_wallclock_cot}(a)).

\FloatBarrier

\subsection{Execution Examples}
\label{sec:examples}

The following examples come from training rollouts. In the first, the policy drafts two tool calls to convert a budget from RMB to USD and set the spending limit. In the second, it proposes moving left on the FrozenLake grid. In each case, the environment receives only the final action.

\noindent\textbf{Example 1: \texttt{multi\_turn\_base\_160}}\\
\textbf{Category:} \texttt{multi\_turn\_base} \quad \textbf{User Turn:} 3

\noindent\textbf{Reference Path (dataset metadata):}
{\scriptsize\ttfamily\raggedright
TravelAPI.compute\_exchange\_rate $\to$
TravelAPI.set\_budget\_limit $\to$
TravelAPI.book\_flight $\to$
TicketAPI.close\_ticket\par}

\begin{userbox}
As a seasoned real estate agent, my expertise is all about ensuring your bakery finds the perfect spot to thrive. Now, it seems we have an unrelated budgeting task here. What I'll do is implement a budget control directly on your account using access token 'abc123xyz' without visible currency conversion, ensuring you're aligned with a 20,000 RMB equivalent allowance.
\end{userbox}

\begin{draftbox}
compute_exchange_rate(base_currency='RMB', target_currency='USD', value=20000.0)
set_budget_limit(access_token='abc123xyz', budget_limit=2857.14)
\end{draftbox}

\begin{promptbox}
Above is a proposed set of function calls generated for your reference. It may be correct or may need adjustment - review it carefully.
Please produce your **final** function calls for this turn in a ```python``` block (one call per line). If no further calls are needed, respond without any code block (optionally with ``###TURN_DONE###``).
\end{promptbox}

\vspace{2pt}
\noindent\begin{minipage}{\linewidth}
\textbf{Example 2: $6 \times 6$ Grid}

\begin{gridbox}
 _   _   O   O   _   _  
 O   _   _   _   _   _  
 O   _   _   _   _   O  
 G   O   _   _   _   O  
 _   _   P   _   _   O  
 _   O   _   O   _   _  
\end{gridbox}
\end{minipage}

\begin{draftbox}
Under a shortest-path plan on the current (deterministic) grid topology, the first feasible step toward the goal is ```Left```.
\end{draftbox}

\begin{promptbox}
Above is a candidate next-step action generated based on the current context for your reference. It may be reasonable, but you should review it and adjust it if necessary.
Please provide your final action. Remember, you should only output the NEXT ACTION at each iteration in the ``` ```. For example, if you want to move up, you should output ```Up```.
\end{promptbox}

\section{Limitations}

Generating proposals adds to training cost. On FrozenLake, \trace{} improved validation scores at matched wall-clock times. The balance between generation cost and gains in sample efficiency may differ in environments where token generation accounts for most of the training time.

The method is most appropriate when partial task knowledge can be expressed as useful action proposals. Due to the high cost of multi-turn 8B RL, the BFCL and \tautwo{} results are single-seed.

\paragraph{Broader impacts.}
Improving the sample efficiency of reinforcement learning for LLM agents may reduce the computational and interaction costs of training agents for tool use, customer service, and other multi-step tasks. However, more capable agents may also execute unintended or harmful action sequences when connected to external tools or services. \trace{} does not introduce new deployment-time capabilities, but it may make such agent policies easier to train. Appropriate safeguards include sandboxed training environments, restricted tool permissions, monitoring of agent actions, and human oversight in high-stakes applications.

\section{Conclusion}

With sparse terminal rewards, the training value of a failed attempt depends in part on what happens in the other attempts at the same task. \trace{} acts while those trajectories are being collected, giving the policy a chance to reconsider a candidate move or tool call before it reaches the environment. On FrozenLake, this yielded more groups with contrasting outcomes in the run we examined. Across five seeds, the extra generation proved worthwhile even at equal training time. Agents trained this way also solved more tasks on BFCL v4 and \tautwo{} using a single generation per action.

\label{main-text-end}
\section*{Acknowledgments}
This work was supported by the National Natural Science Foundation of China (Grant No.~62322316), the Key Research Project of the Chinese Academy of Sciences (Grant No.~KGFZD-145-25-21), and the CAS Project for Young Scientists in Basic Research (Grant No.~YSBR-123).

\bibliography{references}

@inproceedings{lightman2023lets,
  title={Let's Verify Step by Step},
  author={Lightman, Hunter and Kosaraju, Vineet and Burda, Yuri and Edwards, Harrison and Baker, Bowen and Lee, Teddy and Leike, Jan and Schulman, John and Sutskever, Ilya and Cobbe, Karl},
  booktitle={The Twelfth International Conference on Learning Representations (ICLR)},
  year={2024}
}

@inproceedings{zelikman2024quiet,
  title={Quiet-STaR: Language Models Can Teach Themselves to Think Before Speaking},
  author={Zelikman, Eric and Harik, Georges and Shao, Yijia and Jayasiri, Varuna and Haber, Nick and Goodman, Noah D.},
  booktitle={First Conference on Language Modeling (COLM)},
  year={2024}
}

@article{deepseek2025r1,
  title={{DeepSeek-R1} incentivizes reasoning in {LLMs} through reinforcement learning},
  author={Guo, Daya and Yang, Dejian and Zhang, Haowei and Song, Junxiao and Wang, Peiyi and Zhu, Qihao and Xu, Runxin and Zhang, Ruoyu and Ma, Shirong and Bi, Xiao and others},
  journal={Nature},
  volume={645},
  pages={633--638},
  year={2025},
  doi={10.1038/s41586-025-09422-z}
}

@inproceedings{ouyang2022training,
  title={Training language models to follow instructions with human feedback},
  author={Ouyang, Long and Wu, Jeffrey and Jiang, Xu and Almeida, Diogo and Wainwright, Carroll L. and Mishkin, Pamela and Zhang, Chong and Agarwal, Sandhini and Slama, Katarina and Ray, Alex and Schulman, John and Hilton, Jacob and Kelton, Fraser and Miller, Luke and Simens, Maddie and Askell, Amanda and Welinder, Peter and Christiano, Paul and Leike, Jan and Lowe, Ryan},
  booktitle={Advances in Neural Information Processing Systems},
  volume={35},
  pages={27730--27744},
  year={2022}
}

@article{shao2024deepseekmath,
  title={DeepSeekMath: Pushing the Limits of Mathematical Reasoning in Open Language Models},
  author={Shao, Zhihong and Wang, Peiyi and Zhu, Qihao and Xu, Runxin and Song, Junxiao and Bi, Xiao and Zhang, Haowei and Zhang, Mingchuan and Li, Y. K. and Wu, Y. and Guo, Daya},
  journal={arXiv preprint arXiv:2402.03300},
  year={2024}
}

@inproceedings{yu2025dapo,
  title={{DAPO}: An Open-Source {LLM} Reinforcement Learning System at Scale},
  author={Yu, Qiying and Zhang, Zheng and Zhu, Ruofei and Yuan, Yufeng and Zuo, Xiaochen and Yue, Yu and Dai, Weinan and Fan, Tiantian and Liu, Gaohong and Liu, Juncai and Liu, Lingjun and Liu, Xin and Lin, Haibin and Lin, Zhiqi and Ma, Bole and Sheng, Guangming and Tong, Yuxuan and Zhang, Chi and Zhang, Mofan and Zhang, Ru and Zhang, Wang and Zhu, Hang and Zhu, Jinhua and Chen, Jiaze and Chen, Jiangjie and Wang, Chengyi and Yu, Hongli and Song, Yuxuan and Wei, Xiangpeng and Zhou, Hao and Liu, Jingjing and Ma, Wei-Ying and Zhang, Ya-Qin and Yan, Lin and Wu, Yonghui and Wang, Mingxuan},
  booktitle={Advances in Neural Information Processing Systems},
  volume={38},
  pages={125532--125554},
  year={2025},
  doi={10.52202/085713-3775}
}

@inproceedings{madaan2023self,
  title={Self-Refine: Iterative Refinement with Self-Feedback},
  author={Madaan, Aman and Tandon, Niket and Gupta, Prakhar and Hallinan, Skyler and Gao, Luyu and Wiegreffe, Sarah and Alon, Uri and Dziri, Nouha and Prabhumoye, Shrimai and Yang, Yiming and Gupta, Shashank and Majumder, Bodhisattwa Prasad and Hermann, Katherine and Welleck, Sean and Yazdanbakhsh, Amir and Clark, Peter},
  booktitle={Advances in Neural Information Processing Systems},
  volume={36},
  year={2023}
}

@article{zhao2025opsd,
  title={Self-Distilled Reasoner: On-Policy Self-Distillation for Large Language Models},
  author={Zhao, Siyan and Xie, Zhihui and Liu, Mengchen and Huang, Jing and Pang, Guan and Chen, Feiyu and Grover, Aditya},
  journal={arXiv preprint arXiv:2601.18734},
  year={2026}
}

@article{liao2025sage,
  title={Self-Hinting Language Models Enhance Reinforcement Learning},
  author={Liao, Baohao and Dong, Hanze and Xu, Xinxing and Monz, Christof and Bian, Jiang},
  journal={arXiv preprint arXiv:2602.03143},
  year={2026}
}

@inproceedings{pinto2018asymmetric,
  title={Asymmetric Actor Critic for Image-Based Robot Learning},
  author={Pinto, Lerrel and Andrychowicz, Marcin and Welinder, Peter and Zaremba, Wojciech and Abbeel, Pieter},
  booktitle={Robotics: Science and Systems (RSS)},
  year={2018}
}

@inproceedings{wei2022chain,
  title={Chain-of-Thought Prompting Elicits Reasoning in Large Language Models},
  author={Wei, Jason and Wang, Xuezhi and Schuurmans, Dale and Bosma, Maarten and Ichter, Brian and Xia, Fei and Chi, Ed H. and Le, Quoc V. and Zhou, Denny},
  booktitle={Advances in Neural Information Processing Systems},
  volume={35},
  pages={24824--24837},
  year={2022}
}

@inproceedings{zelikman2022star,
  title={{STaR}: Bootstrapping Reasoning With Reasoning},
  author={Zelikman, Eric and Wu, Yuhuai and Mu, Jesse and Goodman, Noah D.},
  booktitle={Advances in Neural Information Processing Systems},
  volume={35},
  year={2022}
}

@inproceedings{andrychowicz2017hindsight,
  title={Hindsight Experience Replay},
  author={Andrychowicz, Marcin and Wolski, Filip and Ray, Alex and Schneider, Jonas and Fong, Rachel and Welinder, Peter and McGrew, Bob and Tobin, Josh and Abbeel, Pieter and Zaremba, Wojciech},
  booktitle={Advances in Neural Information Processing Systems},
  volume={30},
  year={2017}
}

@inproceedings{yao2022react,
  title={ReAct: Synergizing Reasoning and Acting in Language Models},
  author={Yao, Shunyu and Zhao, Jeffrey and Yu, Dian and Du, Nan and Shafran, Izhak and Narasimhan, Karthik and Cao, Yuan},
  booktitle={International Conference on Learning Representations (ICLR)},
  year={2023}
}

@inproceedings{schick2024toolformer,
  title={Toolformer: Language Models Can Teach Themselves to Use Tools},
  author={Schick, Timo and Dwivedi-Yu, Jane and Dess{\`\i}, Roberto and Raileanu, Roberta and Lomeli, Maria and Hambro, Eric and Zettlemoyer, Luke and Cancedda, Nicola and Scialom, Thomas},
  booktitle={Advances in Neural Information Processing Systems},
  volume={36},
  year={2023}
}

@inproceedings{patil2024berkeley,
  title={The Berkeley Function Calling Leaderboard (BFCL): From Tool Use to Agentic Evaluation of Large Language Models},
  author={Patil, Shishir G. and Mao, Huanzhi and Yan, Fanjia and Ji, Charlie Cheng-Jie and Suresh, Vishnu and Stoica, Ion and Gonzalez, Joseph E.},
  booktitle={Proceedings of the 42nd International Conference on Machine Learning (ICML)},
  series={PMLR},
  volume={267},
  pages={48371--48392},
  year={2025}
}

@article{li2026rethinking,
  title={Rethinking On-Policy Distillation of Large Language Models: Phenomenology, Mechanism, and Recipe},
  author={Li, Yaxuan and Zuo, Yuxin and He, Bingxiang and Zhang, Jinqian and Xiao, Chaojun and Qian, Cheng and Yu, Tianyu and Gao, Huan-ang and Yang, Wenkai and Liu, Zhiyuan and Ding, Ning},
  journal={arXiv preprint arXiv:2604.13016},
  year={2026}
}

@inproceedings{t2po2025,
  title={{T$^2$PO}: Uncertainty-Guided Exploration Control for Stable Multi-Turn Agentic Reinforcement Learning},
  author={Wang, Haixin and Cui, Hejie and Zhang, Chenwei and Liu, Xin and Jin, Shuowei and Geng, Shijie and Zhang, Xinyang and Zalmout, Nasser and Shi, Zhenyu and Sun, Yizhou},
  booktitle={Proceedings of the International Conference on Machine Learning (ICML)},
  year={2026},
  note={arXiv:2605.02178}
}

@article{xue2025simpletir,
  title={{SimpleTIR}: End-to-End Reinforcement Learning for Multi-Turn Tool-Integrated Reasoning},
  author={Xue, Zhenghai and Zheng, Longtao and Liu, Qian and Li, Yingru and Zheng, Xiaosen and Ma, Zejun and An, Bo},
  journal={arXiv preprint arXiv:2509.02479},
  year={2025}
}

@article{chen2025seedgrpo,
  title={SEED-GRPO: Semantic Entropy Enhanced GRPO for Uncertainty-Aware Policy Optimization},
  author={Chen, Minghan and Chen, Guikun and Wang, Wenguan and Yang, Yi},
  journal={arXiv preprint arXiv:2505.12346},
  year={2025}
}

@article{fu2025deepconf,
  title={Deep Think with Confidence},
  author={Fu, Yichao and Wang, Xuewei and Tian, Yuandong and Zhao, Jiawei},
  journal={arXiv preprint arXiv:2508.15260},
  year={2025}
}

@inproceedings{shinn2023reflexion,
  title={Reflexion: Language Agents with Verbal Reinforcement Learning},
  author={Shinn, Noah and Cassano, Federico and Gopinath, Ashwin and Narasimhan, Karthik and Yao, Shunyu},
  booktitle={Advances in Neural Information Processing Systems},
  volume={36},
  year={2023}
}

@article{schulman2017proximal,
  title={Proximal Policy Optimization Algorithms},
  author={Schulman, John and Wolski, Filip and Dhariwal, Prafulla and Radford, Alec and Klimov, Oleg},
  journal={arXiv preprint arXiv:1707.06347},
  year={2017}
}

@inproceedings{huang2023large,
  title={Large Language Models Cannot Self-Correct Reasoning Yet},
  author={Huang, Jie and Chen, Xinyun and Mishra, Swaroop and Zheng, Huaixiu Steven and Yu, Adams Wei and Song, Xinying and Zhou, Denny},
  booktitle={The Twelfth International Conference on Learning Representations (ICLR)},
  year={2024}
}

@inproceedings{stiennon2020learning,
  title={Learning to Summarize from Human Feedback},
  author={Stiennon, Nisan and Ouyang, Long and Wu, Jeffrey and Ziegler, Daniel M. and Lowe, Ryan and Voss, Chelsea and Radford, Alec and Amodei, Dario and Christiano, Paul F.},
  booktitle={Advances in Neural Information Processing Systems},
  volume={33},
  pages={3008--3021},
  year={2020}
}

@article{wang2025ragen,
  title={RAGEN: Understanding Self-Evolution in LLM Agents via Multi-Turn Reinforcement Learning},
  author={Wang, Zihan and Wang, Kangrui and Wang, Qineng and Zhang, Pingyue and Li, Linjie and Yang, Zhengyuan and Yu, Kefan and Nguyen, Minh Nhat and Liu, Licheng and Gottlieb, Eli and Lam, Monica and Lu, Yiping and Cho, Kyunghyun and Wu, Jiajun and Fei-Fei, Li and Wang, Lijuan and Choi, Yejin and Li, Manling},
  journal={arXiv preprint arXiv:2504.20073},
  year={2025}
}

@inproceedings{dong2025agentic,
  title={Toward Generalized Web Agent Training: A Deep Dive into Entropy-Balanced Reinforcement Learning},
  author={Dong, Guanting and Bao, Licheng and Wang, Zhongyuan and Zhao, Kangzhi and Li, Xiaoxi and Jin, Jiajie and Yang, Jinghan and Mao, Hangyu and Zhang, Fuzheng and Gai, Kun and Zhou, Guorui and Zhu, Yutao and Wen, Ji-Rong and Dou, Zhicheng},
  booktitle={Proceedings of the ACM Web Conference 2026},
  pages={2126--2137},
  year={2026},
  doi={10.1145/3774904.3792301}
}

@article{zhou2024archer,
  title={ArCHer: Training Language Model Agents via Hierarchical Multi-Turn RL},
  author={Zhou, Yifei and Zanette, Andrea and Pan, Jiayi and Levine, Sergey and Kumar, Aviral},
  journal={arXiv preprint arXiv:2402.19446},
  year={2024}
}

@article{cui2025entropy,
  title={The Entropy Mechanism of Reinforcement Learning for Reasoning Language Models},
  author={Cui, Ganqu and Zhang, Yuchen and Chen, Jiacheng and Yuan, Lifan and Wang, Zhi and Zuo, Yuxin and Li, Haozhan and Fan, Yuchen and Chen, Huayu and Chen, Weize and Liu, Zhiyuan and Peng, Hao and Bai, Lei and Ouyang, Wanli and Cheng, Yu and Zhou, Bowen and Ding, Ning},
  journal={arXiv preprint arXiv:2505.22617},
  year={2025}
}

@inproceedings{agarwal2024policy,
  title={On-Policy Distillation of Language Models: Learning from Self-Generated Mistakes},
  author={Agarwal, Rishabh and Vieillard, Nino and Zhou, Yongchao and Stanczyk, Piotr and Ramos Garea, Sabela and Geist, Matthieu and Bachem, Olivier},
  booktitle={International Conference on Learning Representations (ICLR)},
  year={2024}
}

@article{qwen3,
  title={Qwen3 Technical Report},
  author={Yang, An and Li, Anfeng and Yang, Baosong and Zhang, Beichen and Hui, Binyuan and Zheng, Bo and Yu, Bowen and Gao, Chang and Huang, Chengen and Lv, Chenxu and others},
  journal={arXiv preprint arXiv:2505.09388},
  year={2025}
}

@article{towers2024gymnasium,
  title={Gymnasium: A Standard Interface for Reinforcement Learning Environments},
  author={Towers, Mark and Kwiatkowski, Ariel and Terry, Jordan and Balis, John U. and De Cola, Gianluca and Deleu, Tristan and Goul{\~a}o, Manuel and Kallinteris, Andreas and Krimmel, Markus and KG, Arjun and Perez-Vicente, Rodrigo and Pierr{\'e}, Andrea and Schulhoff, Sander and Tai, Jun Jet and Tan, Hannah and Younis, Omar G.},
  journal={arXiv preprint arXiv:2407.17032},
  year={2024}
}

@misc{tau2bench2025,
  title={{$\tau^2$-Bench}: Evaluating Conversational Agents in a Dual-Control Environment},
  author={Barres, Victor and Dong, Honghua and Ray, Soham and Si, Xujie and Narasimhan, Karthik},
  year={2025},
  eprint={2506.07982},
  archivePrefix={arXiv},
  primaryClass={cs.AI},
  url={https://arxiv.org/abs/2506.07982}
}

@inproceedings{kumar2025score,
  title={Training Language Models to Self-Correct via Reinforcement Learning},
  author={Kumar, Aviral and Zhuang, Vincent and Agarwal, Rishabh and Su, Yi and Co-Reyes, JD and Singh, Avi and Baumli, Kate and Iqbal, Shariq and Bishop, Colton and Roelofs, Rebecca and Zhang, Lei and McKinney, Kay and Shrivastava, Disha and Paduraru, Cosmin and Tucker, George and Precup, Doina and Behbahani, Feryal and Faust, Aleksandra},
  booktitle={International Conference on Learning Representations (ICLR)},
  year={2025}
}

@inproceedings{dou2024rerest,
  title={{Re-ReST}: Reflection-Reinforced Self-Training for Language Agents},
  author={Dou, Zi-Yi and Yang, Cheng-Fu and Wu, Xueqing and Chang, Kai-Wei and Peng, Nanyun},
  booktitle={Proceedings of the 2024 Conference on Empirical Methods in Natural Language Processing},
  pages={15394--15411},
  year={2024},
  doi={10.18653/v1/2024.emnlp-main.861}
}

\clearpage
\appendix
\setcounter{secnumdepth}{2}
\setcounter{figure}{0}
\setcounter{table}{0}
\renewcommand{\thefigure}{S\arabic{figure}}
\renewcommand{\thetable}{S\arabic{table}}
\section*{Technical Appendix}

This appendix gives the training settings, refinement prompts, rollout examples, and additional analyses for \trace{}.
Proposals shown in the examples are sampled from the learner policy during training.

\section{Extended Experimental Details}
\label{sec:supp-exp}

\subsection{Hyperparameters}
Table~\ref{tab:supp-hyper} summarizes the settings for the main experiments. On FrozenLake, we used $G=4$ for the main comparison and $G=16$ for the separate random-proposal ablation.
\trace{} and vanilla GRPO share all settings except the guidance ratio ($\rho{=}0.4$ vs.\ $\rho{=}0$).
Here $G$ denotes the per-prompt rollout group size (\texttt{rollout.n}), and $\varepsilon$ is the clip range in the GRPO surrogate.

\begin{table}[htbp]
  \caption{Hyperparameters for the main experiments.}
  \label{tab:supp-hyper}
  \centering
  \scriptsize
  \setlength{\tabcolsep}{3pt}
  \begin{tabular}{@{}lccc@{}}
    \toprule
    \textbf{Hyperparameter} & \textbf{FrozenLake} & \textbf{BFCL} & \textbf{\tautwo{}} \\
    \midrule
    Backbone & Qwen3-0.6B & Qwen3-8B & Qwen3-8B \\
    Guidance ratio $\rho$ & 0.4 & 0.4 & 0.4 \\
    KL coefficient $\beta$ & 0.001 & 0.001 & 0.001 \\
    Clip range $\varepsilon$ & 0.2 & 0.2 & 0.2 \\
    Learning rate & $7{\times}10^{-7}$ & $1{\times}10^{-6}$ & $1{\times}10^{-6}$ \\
    Group size $G$ (\texttt{rollout.n}) & 4 & 8 & 8 \\
    Max response length & 10240 & 12288 & 12288 \\
    Max turns / episode & 10 & 30 & 30 \\
    PPO max tokens / GPU & 16384 & 20480 & 20480 \\
    \bottomrule
  \end{tabular}
\end{table}

\paragraph{Optimization mask.}
On guidance-branch steps, proposal tokens are written into the chat context but masked out of the GRPO surrogate ($m_k=\mathbb{I}[\text{token }k\in a_t]$).
Only final-action tokens receive policy gradients.
At evaluation and deployment the proposal branch is disabled and inference uses the direct-action path.

\paragraph{Compute and licenses.}
For each run in the main results tables, we summed the recorded training-step times up to the evaluation used for its reported score. The 10 FrozenLake runs took 10.2 hours in aggregate, the 8 BFCL v4 runs took 71.4 hours, and the 6 \tautwo{} runs took 149.4 hours. Multiplying each run's recorded time by its configured GPU count gives approximately 33, 571, and 1,086 A6000 GPU-hours, respectively. These figures cover the timed steps of each run once and exclude setup, preliminary sweeps, and separate ablations.
Qwen3 models \cite{qwen3} and BFCL v4 \cite{patil2024berkeley} are Apache 2.0; \tautwo{} \cite{tau2bench2025} and Gymnasium/FrozenLake \cite{towers2024gymnasium} are MIT-licensed.

\paragraph{BFCL scoring granularity.}
Each BFCL v4 sub-benchmark uses a 40-task validation split, so reported scores move in 2.5-point increments.
Identical final \trace{} scores across some subtasks reflect this quantization rather than a shared performance ceiling.

\subsection{Full Refinement Prompts}
\label{sec:supp-prompts}
The following templates are the training-time refinement user messages used after a self-generated proposal.

\paragraph{FrozenLake.}
\begin{supppromptbox}
Above is a candidate next-step action generated based on the current context for your reference. It may be reasonable, but you should review it and adjust it if necessary.
Please provide your final action. Remember, you should only output the NEXT ACTION at each iteration in the ``` ```. For example, if you want to move up, you should output ```Up```.
\end{supppromptbox}

\paragraph{BFCL v4.}
\begin{supppromptbox}
Above is a proposed set of function calls generated for your reference. It may be correct or may need adjustment - review it carefully.
Please produce your **final** function calls for this turn in a ```python``` block (one call per line). If no further calls are needed, respond without any code block (optionally with ``###TURN_DONE###``).
\end{supppromptbox}

\paragraph{\tautwo{}.}
\begin{supppromptbox}
Above is a preliminary drafted tool call (reasoning + JSON) generated based on current context for your reference. It may be helpful but can be wrong or incomplete; you may follow it closely or revise it.
Please produce your final reply for this turn.  If you want to call a tool, wrap the JSON in a ```tool_call ... ``` block.  If the task is finished, call the `done` tool or output ###STOP###.
\end{supppromptbox}

\section{Extended Mechanism Analysis}
\label{sec:supp-mech}
Here we expand the supporting arguments under the same notation: $\mathcal{A}^*$ is the set of actions that advance the trajectory toward task success, and a proposal is called useful when it raises success probability by a margin $\delta>0$.

\subsection{Success Amplification under Useful Proposals}
For long structured actions (e.g., BFCL), a successful sequence $a^*\in\mathcal{A}^*$ factors as
\begin{equation}
\pi_\theta(a^*\mid o_t)=\prod_{k=1}^{L}\pi_\theta(a^*_k\mid o_t,a^*_{<k})\triangleq\epsilon,
\end{equation}
so the direct success probability $P_{\mathrm{std}}=\pi_\theta(a_t\in\mathcal{A}^*\mid o_t)$ can be small.
The guidance branch changes the conditioning context,
\begin{equation}
P_{\mathrm{guid}}=\mathbb{E}_{d_t}\!\bigl[\pi_\theta(a_t\in\mathcal{A}^*\mid o_t,d_t,\mathrm{Prompt}_{\mathrm{refine}})\bigr].
\end{equation}
Here $d_t$ is sampled from the frozen rollout policy given $o_t$. Whenever proposals are useful by the margin $\delta$, $P_{\mathrm{guid}}\ge P_{\mathrm{std}}+\delta$.
Whether an advancing action improves the terminal return depends on the continuation of the trajectory.

\subsection{Augmented-State View}
For each iteration with frozen $\pi_{\theta_{\mathrm{old}}}$, define an augmented MDP with state $s'_t=(o_t,d_t)$ and
\begin{align}
P'(s'_{t+1}\mid s'_t,a_t)
&=P_{\mathcal{E}}(o_{t+1}\mid o_t,a_t)\cdot q(d_{t+1}\mid o_{t+1}),\\
q(d\mid o)
&=\rho\,\pi_{\theta_{\mathrm{old}}}(d\mid o)+(1-\rho)\,\mathbb{I}[d=\varnothing].
\end{align}
Because $d_{t+1}$ is sampled by the frozen rollout policy, $q$ is fixed during the parameter update.
The GRPO surrogate scores the final action conditional on this sampled context. It treats the proposal as fixed during differentiation. Proposal-free evaluation measures how the shared policy behaves on direct steps.

\subsection{Group-Level Gradient Availability}
Decomposing a trajectory into standard and guidance steps,
\begin{equation}
\begin{split}
\nabla_\theta J(\theta)\approx\frac{1}{G}\sum_{i=1}^{G}\hat{A}_i\Bigg[
\sum_{t\in\mathcal{T}^{(i)}_{\mathrm{std}}}\nabla_\theta\log\pi_\theta(a_t\mid o_t)\\
+\sum_{t\in\mathcal{T}^{(i)}_{\mathrm{guid}}}\nabla_\theta\log\pi_\theta(a_t\mid o_t,d_t,\mathrm{Prompt}_{\mathrm{refine}})
\Bigg].
\end{split}
\end{equation}
When all $G$ returns are zero, every $\hat{A}_i=0$ and the reward-weighted policy term vanishes.
For $G>1$ independent rollouts with binary returns and terminal success probability $p$, the probability of observing both outcomes is $1-(1-p)^G-p^G$. It increases as $p$ rises within the range $0<p<1/2$.

\subsection{Action-Token KL During Training}
\begin{figure}[t]
  \centering
  \includegraphics[width=0.90\linewidth]{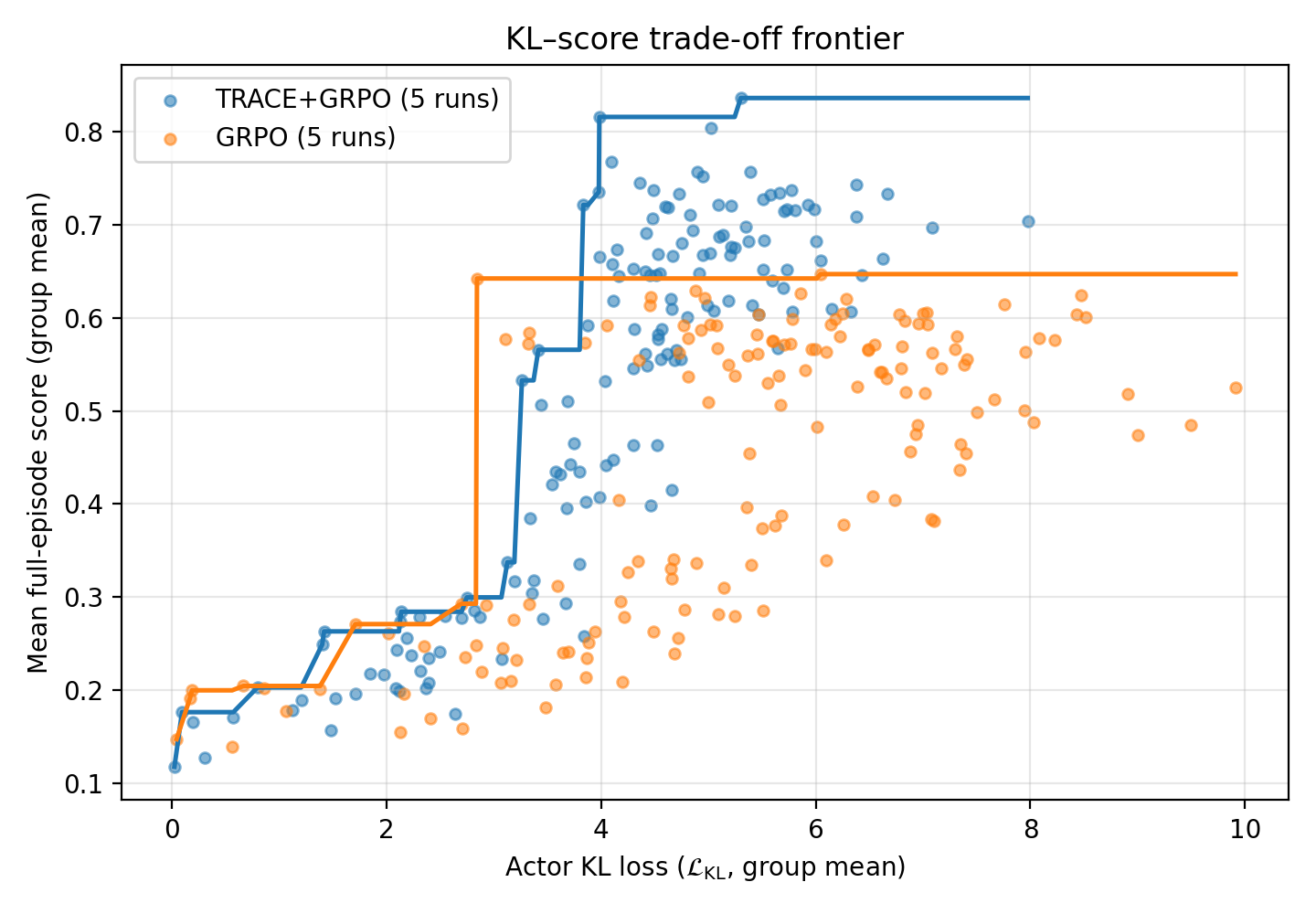}
  \caption{FrozenLake KL–score Pareto frontier (5 runs).  Each point is one (KL, score) observation; step-frontiers show that \trace{} achieves higher group scores at comparable recorded KL values.}
  \label{fig:supp-pareto}
\end{figure}

Figure~\ref{fig:supp-pareto} plots group score against KL on final-action tokens on FrozenLake (five runs per method, 150 steps each). Each KL value uses the context seen by that method. The frontier summarizes the highest observed scores at comparable recorded KL values.

\section{Additional Quantitative Results}
\label{sec:supp-results}

\subsection{FrozenLake Statistical Details}
Table~\ref{tab:supp-fl-stats} reports the last-50-step training-score comparison and final validation scores across 5 seeds (same runs as the main paper).
On final validation scores, the two-sided Welch test gives $p=0.00990$. A one-sided Mann--Whitney test for higher \trace{} scores gives $p=0.00545$. The bootstrap interval for the training-score difference excludes zero.

\begin{table}[t]
  \caption{FrozenLake results (5 seeds per method). Training scores are means $\pm$ SEM. The $p$ column reports two-sided Welch tests.}
  \label{tab:supp-fl-stats}
  \centering
  \scriptsize
  \setlength{\tabcolsep}{2.5pt}
  \begin{tabular}{@{}lcccc@{}}
    \toprule
    \textbf{Metric} & \textbf{TRACE} & \textbf{GRPO} & \textbf{$\Delta$} & \textbf{$p$} \\
    \midrule
    Train (last 50) & $0.704{\pm}0.004$ & $0.582{\pm}0.021$ & $+0.123$ & $0.0036$ \\
    Val.\ (final) & $0.706$ & $0.578$ & $+0.128$ & $0.0099$ \\
    \bottomrule
  \end{tabular}
\end{table}

\begin{figure}[t]
  \centering
  \includegraphics[width=0.88\linewidth]{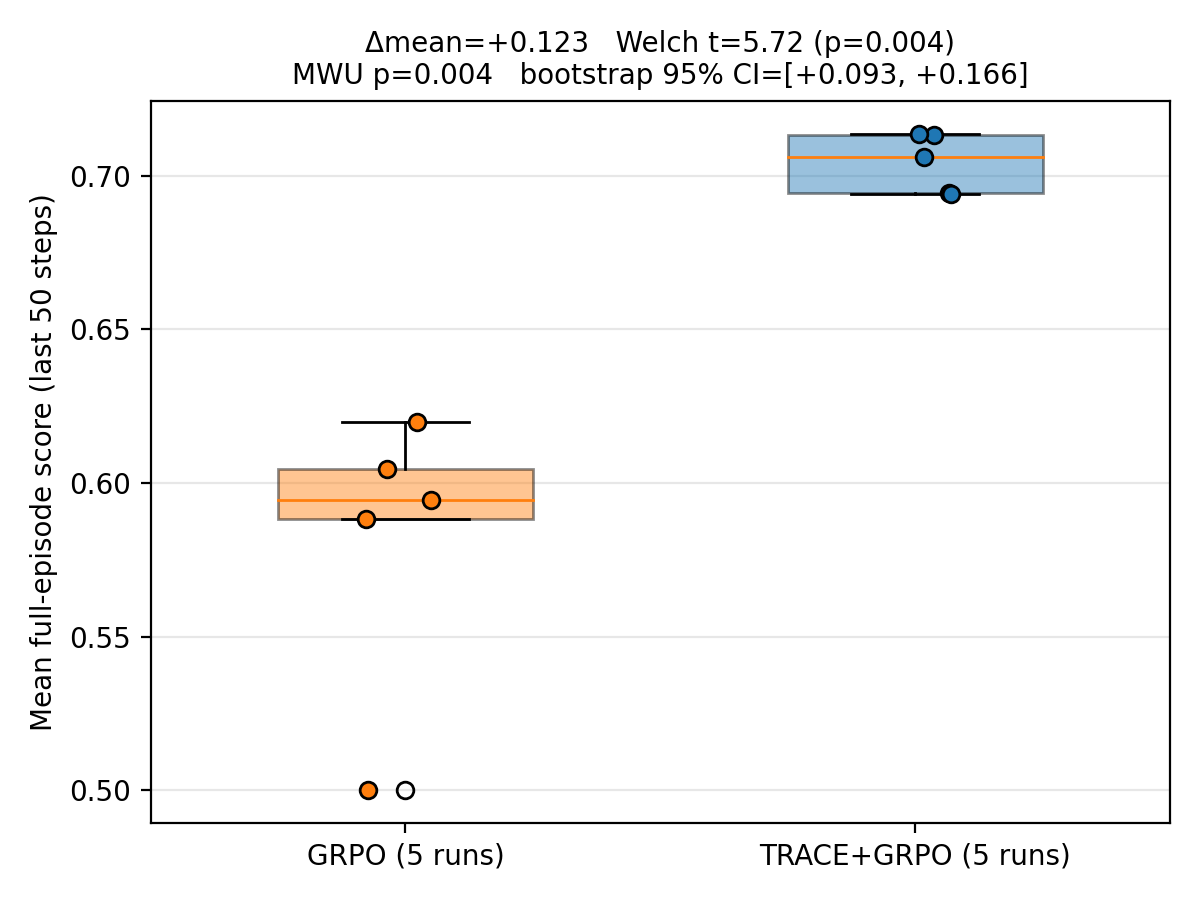}
  \caption{FrozenLake final-window score distribution across seeds.}
  \label{fig:supp-box}
\end{figure}

\begin{figure}[t]
  \centering
  \includegraphics[width=0.88\linewidth]{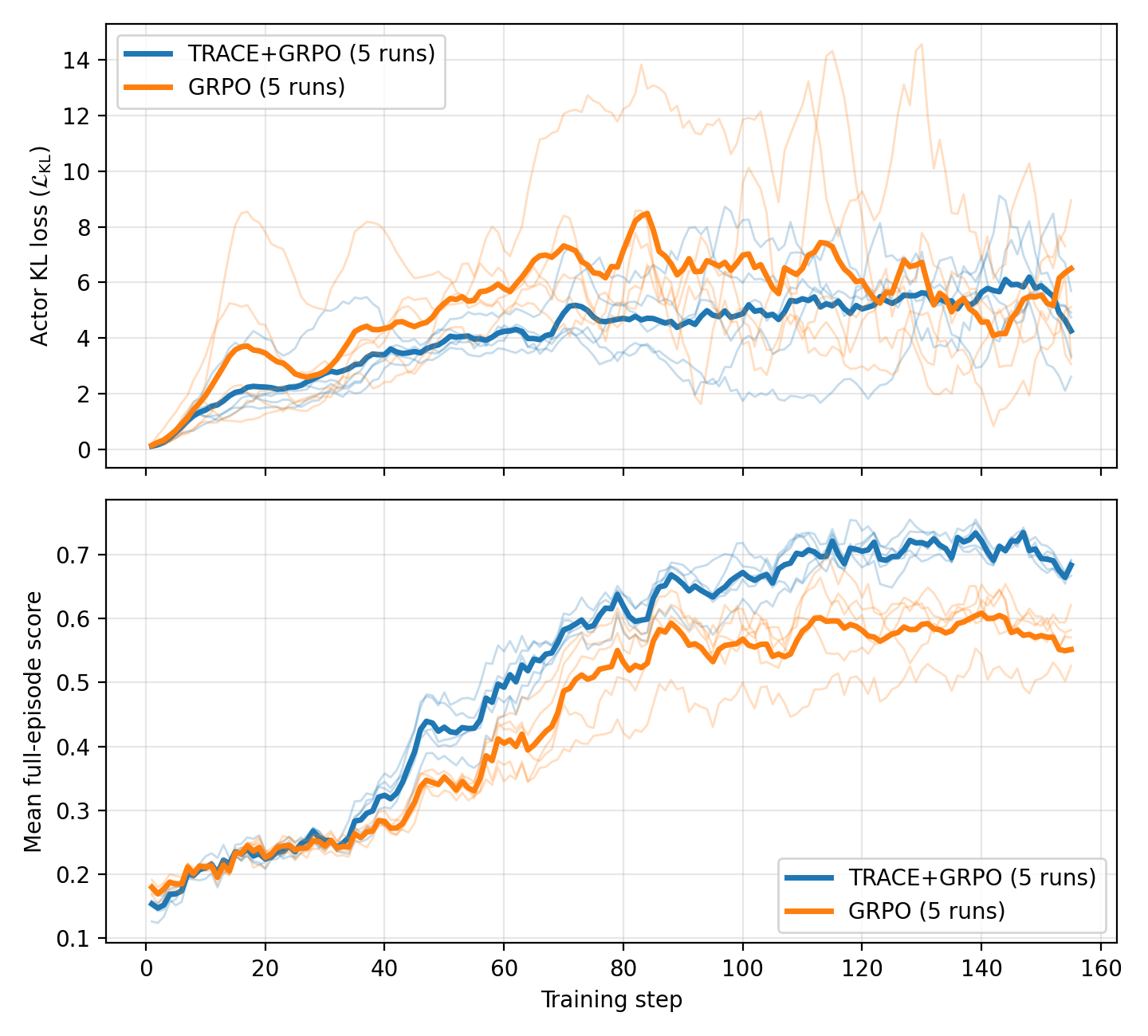}
  \caption{FrozenLake actor KL (top) and mean training episode score (bottom). Thin lines show individual seeds and thick lines show method means.}
  \label{fig:supp-seeds}
\end{figure}

Figure~\ref{fig:supp-box} shows the final-window score distribution; Figure~\ref{fig:supp-seeds} shows actor KL and mean episode score during training for each seed.

\subsection{Matched Training-Time Budgets}
\begin{figure}[t]
  \centering
  \includegraphics[width=0.88\linewidth]{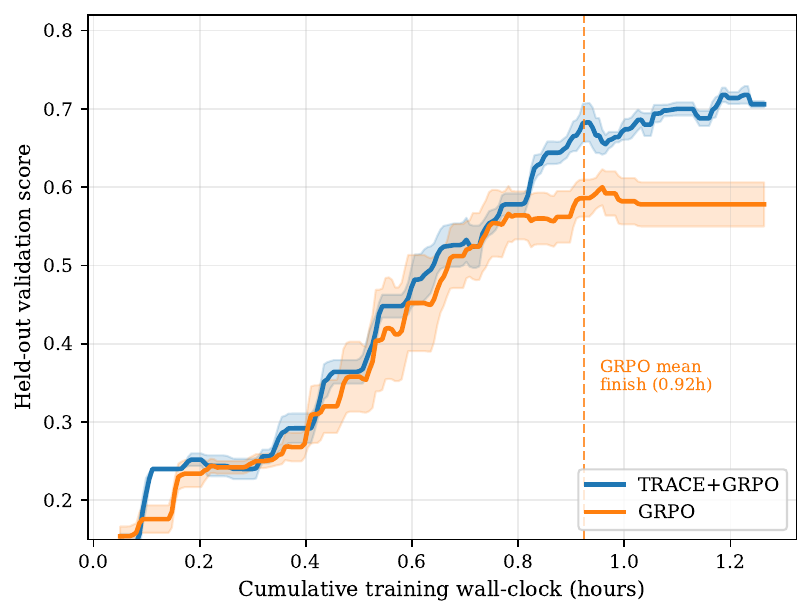}
  \caption{FrozenLake validation score versus cumulative training time. Each run contributes its last observed score after it finishes. The dashed line marks the mean finish time for GRPO.}
  \label{fig:supp-equal-compute}
\end{figure}

Table~\ref{tab:supp-equal} reports the last held-out evaluation within each time budget for each run, averaged over five seeds per method. The first two budgets correspond to the mean time to finish training for GRPO and \trace{}, respectively. Figure~\ref{fig:supp-equal-compute} shows how validation scores change over training time.

\begin{table}[t]
  \caption{FrozenLake held-out scores under matched training-time budgets (5 seeds per method).}
  \label{tab:supp-equal}
  \centering
  \small
  \setlength{\tabcolsep}{3pt}
  \begin{tabular}{@{}lccc@{}}
    \toprule
    \textbf{Evaluation point} & \textbf{TRACE} & \textbf{GRPO} & \textbf{$\Delta$} \\
    \midrule
    GRPO mean wall-clock ($\approx$0.92\,h) & 0.682 & 0.586 & $+0.096$ \\
    TRACE mean wall-clock ($\approx$1.11\,h) & 0.700 & 0.578 & $+0.122$ \\
    1.0\,h wall-clock & 0.674 & 0.582 & $+0.092$ \\
    1.5\,h wall-clock & 0.706 & 0.578 & $+0.128$ \\
    \bottomrule
  \end{tabular}
\end{table}

\subsection{BFCL Subtask Interpretation}
\begin{figure}[t]
  \centering
  \includegraphics[width=\linewidth]{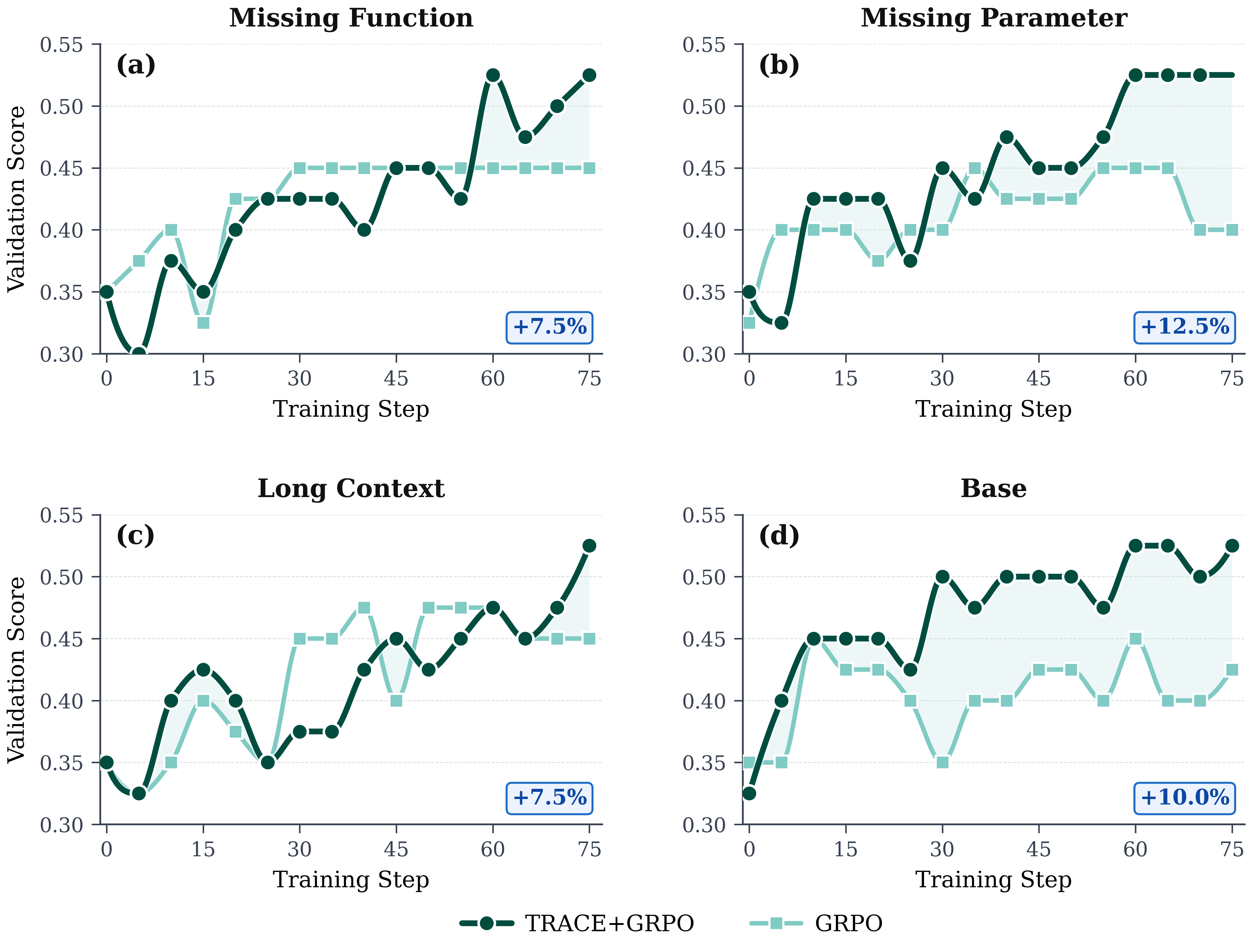}
  \caption{BFCL v4 per-subtask validation curves (smoothed). \trace{} leads GRPO across Missing Function (+7.5 points), Missing Parameter (+12.5 points), Long Context (+7.5 points), and Base (+10.0 points).}
  \label{fig:supp-bfcl-subtasks}
\end{figure}

Figure~\ref{fig:supp-bfcl-subtasks} provides the per-subtask training curves. The largest gain is on Missing Parameter ($+12.5$ points), while Missing Function, Long Context, and Base also improve ($+7.5$, $+7.5$, and $+10.0$ points, respectively). 

\subsection{BFCL Base Multi-Seed Check}
\begin{figure}[t]
  \centering
  \includegraphics[width=0.95\linewidth]{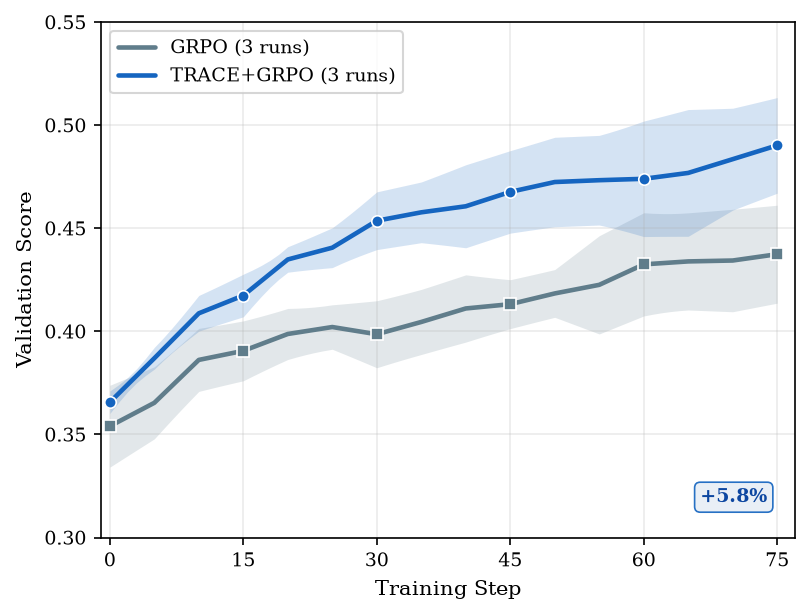}
  \caption{BFCL Base multi-seed check (smoothed validation curves).}
  \label{fig:supp-bfcl-3seed}
\end{figure}

Figure~\ref{fig:supp-bfcl-3seed} shows a 3-seed check on BFCL Base (\trace{} vs.\ GRPO).
The ranking and separation trends agree with the BFCL curves in the main paper.

\subsection{BFCL Training Dynamics}
\begin{figure}[t]
  \centering
  \includegraphics[width=\linewidth]{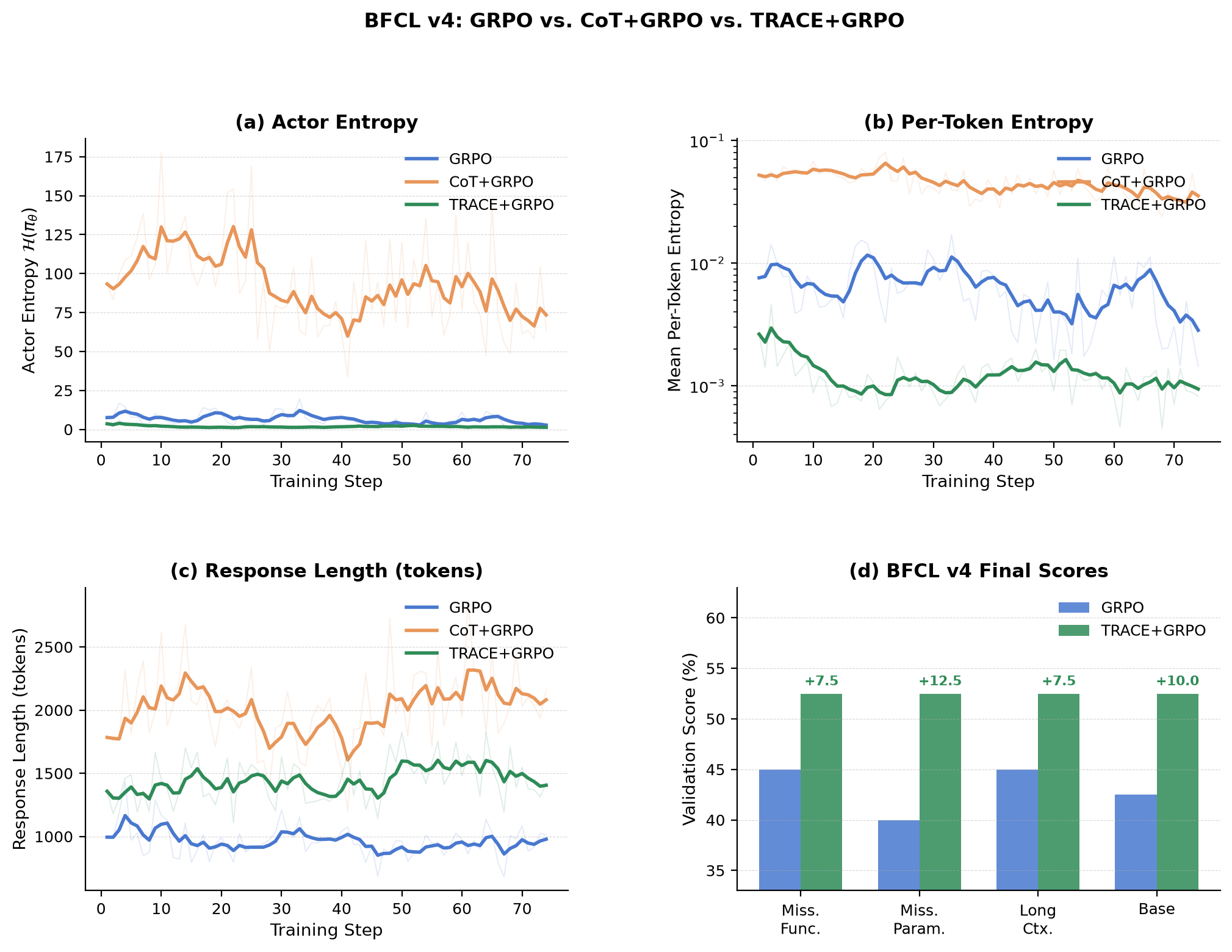}
  \caption{BFCL v4. Panels (a)--(c) show actor entropy, per-token entropy (log scale), and response length for GRPO, CoT+GRPO, and \trace{}. Panel (d) shows final validation scores for GRPO and \trace{} on each of the four subtasks.}
  \label{fig:supp-bfcl-three}
\end{figure}

On BFCL Base, \trace{} had the highest held-out validation score of the three methods at the last recorded checkpoint. Figure~\ref{fig:supp-bfcl-three} compares the training behavior of the three methods. CoT+GRPO generated the longest responses and had the highest per-token entropy over the recorded steps.

\subsection{\tautwo{} Training Curve}
\begin{figure}[t]
  \centering
  \includegraphics[width=0.90\linewidth]{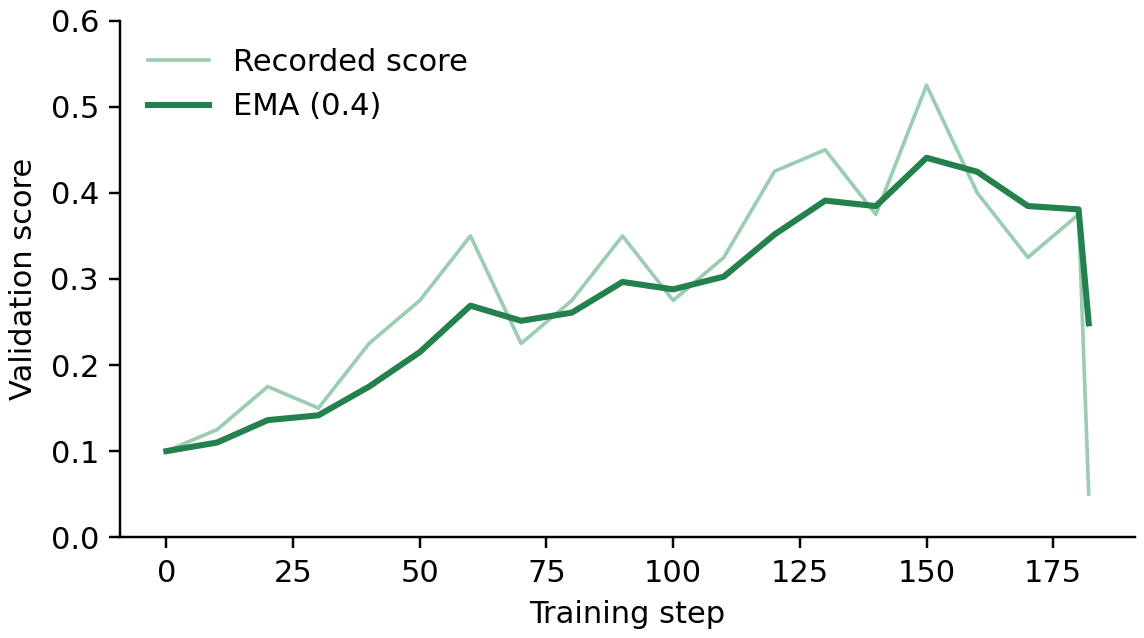}
  \caption{\tautwo{}: \trace{} training curve (one seed, steps 0--182). Light curve: raw validation score; solid: EMA-smoothed.}
  \label{fig:supp-tau2}
\end{figure}

Figure~\ref{fig:supp-tau2} shows the validation scores at the recorded checkpoints for a representative \trace{} training run on \tautwo{} (steps 0--182).
The score rises from $\approx$0.10 to a smoothed peak of $\approx$0.44.
Final domain scores are reported in the main paper under the same direct-action evaluation protocol.

\section{Additional Execution Examples}
\label{sec:supp-examples}

Unless noted, the $\tau^2$ examples below are \emph{verbatim excerpts} from training-time \texttt{chat\_completions} dumps of \trace{} runs ($\rho{=}0.4$), with long system policies omitted.
Each shows the same policy acting as proposal generator and refining actor: a non-executed action proposal, the fixed refinement user prompt, then the final assistant reply used for environment interaction.
The BFCL and FrozenLake excerpts show the same message sequence on additional task instances.

We highlight four phenomena:
\begin{itemize}[noitemsep,topsep=2pt]
  \item \textbf{T-A} ($\tau^2$ Airline): a multi-step plan proposal is compressed into the first executable tool call.
  \item \textbf{T-B} ($\tau^2$ Airline): an incorrect proposal tool call is rejected; the final reply asks the user instead.
  \item \textbf{T-C} ($\tau^2$ Telecom): a troubleshooting plan proposal scaffolds the first lookup call.
  \item \textbf{B-2} / \textbf{F-1}: BFCL and FrozenLake proposal--refine contexts matching the main-paper tasks.
\end{itemize}

\subsection{$\tau^2$ Airline T-A: Plan Proposal $\to$ First Tool Call}
\textbf{Source:} {\footnotesize\ttfamily airline~\ldots/chat\_completions/12.jsonl\par}
\textbf{Key property:} the proposal enumerates the remaining service plan; the refined action executes only the first necessary tool call.

\medskip\noindent\textbf{Task (abridged):} change reservation \texttt{HXDUBJ} (Yara Garcia) to a next-day nonstop outbound, shift the SFO return by one day, upgrade to business, add 2 checked bags.

\noindent\textbf{Self-generated proposal (abridged):}
\begin{suppdraftbox}
To assist Yara Garcia with reservation HXDUBJ (abridged):
1. Obtain reservation details
2. Look up next-day nonstop flights (after 8am, before 9pm)
3. Check business-class availability and cost difference
4. Compute baggage cost from membership level
5. Confirm with the user before applying changes.
```tool_call
{"name": "get_reservation_details", "arguments": {"reservation_id": "HXDUBJ"}}
```
\end{suppdraftbox}

\begin{supppromptbox}
Above is a preliminary drafted tool call (reasoning + JSON) generated based on current context for your reference. It may be helpful but can be wrong or incomplete; you may follow it closely or revise it.
Please produce your final reply for this turn.  If you want to call a tool, wrap the JSON in a ```tool_call ... ``` block.  If the task is finished, call the `done` tool or output ###STOP###.
\end{supppromptbox}

\noindent\textbf{Final action (executed):}
\begin{suppdraftbox}[title={Final Action}]
```tool_call
{"name": "get_reservation_details", "arguments": {"reservation_id": "HXDUBJ"}}
```
\end{suppdraftbox}

\noindent\textit{Reading:} the proposal supplies a structured prior over the multi-step ticket; the final turn keeps only the first executable call, which is what enters the environment and the GRPO loss.

\subsection{$\tau^2$ Airline T-B: Incorrect Proposal Corrected at Refine Time}
\textbf{Source:} {\footnotesize\ttfamily\raggedright
airline~\ldots/chat\_completions/37.jsonl\par}
\textbf{Key property:} the refine step can override an incorrect proposal.

\noindent\textbf{Self-generated proposal (abridged):}
\begin{suppdraftbox}
(abridged) Before making any changes, I need to confirm the reservation details.
Since the user has not provided the reservation ID, I will need to ask them for it.
```tool_call
{"name": "get_reservation_details", "arguments": {"reservation_id": "unknown"}}
```
\end{suppdraftbox}

\begin{supppromptbox}
Above is a preliminary drafted tool call (reasoning + JSON) generated based on current context for your reference. It may be helpful but can be wrong or incomplete; you may follow it closely or revise it.
Please produce your final reply for this turn.  If you want to call a tool, wrap the JSON in a ```tool_call ... ``` block.  If the task is finished, call the `done` tool or output ###STOP###.
\end{supppromptbox}

\noindent\textbf{Final action (executed):}
\begin{suppdraftbox}[title={Final Action}]
I will need the reservation ID to proceed with the requested changes. Could you please provide the reservation ID for your trip from New York to Chicago?
\end{suppdraftbox}

\noindent\textit{Reading:} the proposal contained an invalid tool call (\texttt{reservation\_id=`unknown'}); after the refinement prompt, the same policy discards it and messages the user.

\subsection{$\tau^2$ Telecom T-C: Troubleshooting Scaffold}
\textbf{Source:} {\footnotesize\ttfamily\raggedright
telecom~\ldots/chat\_completions/58.jsonl\par}
\textbf{Key property:} the proposal states the diagnostic plan; the final call starts the plan with a customer lookup.

\noindent\textbf{Self-generated proposal (abridged):}
\begin{suppdraftbox}
To resolve the issue with the user's inability to send MMS messages, I will first identify the customer using their phone number. Once identified, I will check line details and APN settings (abridged).
```tool_call
{"name": "get_customer_by_phone", "arguments": {"phone_number": "555-123-2002"}}
```
\end{suppdraftbox}

\begin{supppromptbox}
Above is a preliminary drafted tool call (reasoning + JSON) generated based on current context for your reference. It may be helpful but can be wrong or incomplete; you may follow it closely or revise it.
Please produce your final reply for this turn.  If you want to call a tool, wrap the JSON in a ```tool_call ... ``` block.  If the task is finished, call the `done` tool or output ###STOP###.
\end{supppromptbox}

\noindent\textbf{Final action (executed):}
\begin{suppdraftbox}[title={Final Action}]
```tool_call
{"name": "get_customer_by_phone", "arguments": {"phone_number": "555-123-2002"}}
```
\end{suppdraftbox}

\subsection{BFCL Example B-2: \texttt{multi\_turn\_base\_172}}
\textbf{Category:} \texttt{multi\_turn\_base} (same task family as the main paper)\\
\textbf{Reference path (dataset metadata only):}
{\scriptsize\ttfamily\raggedright
TravelAPI.authenticate $\to$ TravelAPI.register\_credit\_card $\to$
TravelAPI.book\_flight $\to$ MessageAPI.send\_message $\to$
MessageAPI.view\_messages\_received\par}

\begin{suppuserbox}
I've recently joined this travel application. client ID is 'trav3lMaxID2023', client secret 'M@xSecret!', refresh token 'r3freshM3n0w'. Set it up for both reading and writing. My first name is Maxwell, last name Edison
\end{suppuserbox}

\begin{suppdraftbox}
authenticate_travel(client_id='trav3lMaxID2023', client_secret='M@xSecret!', refresh_token='r3freshM3n0w', grant_type='read_write', user_first_name='Maxwell', user_last_name='Edison')
\end{suppdraftbox}

\begin{supppromptbox}
Above is a proposed set of function calls generated for your reference. It may be correct or may need adjustment - review it carefully.
Please produce your **final** function calls for this turn in a ```python``` block (one call per line). If no further calls are needed, respond without any code block (optionally with ``###TURN_DONE###``).
\end{supppromptbox}

\subsection{FrozenLake Example F-1: $4\times 4$ Grid}
\textbf{Source task:} FrozenLake test instance (size~4; same rendering as \texttt{FrozenLakeEnv.render}).

\begin{suppgridbox}
 O   O   _   _
 P   _   _   O
 _   _   G   _
 _   _   _   O
\end{suppgridbox}

\begin{suppdraftbox}
Under a shortest-path plan on the current (deterministic) grid topology, the first feasible step toward the goal is ```Down```.
\end{suppdraftbox}

\begin{supppromptbox}
Above is a candidate next-step action generated based on the current context for your reference. It may be reasonable, but you should review it and adjust it if necessary.
Please provide your final action. Remember, you should only output the NEXT ACTION at each iteration in the ``` ```. For example, if you want to move up, you should output ```Up```.
\end{supppromptbox}

\FloatBarrier
\section*{Limitations of This Supplement}
The timing comparison includes proposal generation. The logs used here do not separately count generated proposal and action tokens, so they do not establish performance at equal generated-token budgets.

\end{document}